\documentclass{article}

\usepackage[main, final]{neurips_2026}
\usepackage[utf8]{inputenc} % allow utf-8 input
\usepackage[T1]{fontenc}    % use 8-bit T1 fonts
\usepackage{hyperref}       % hyperlinks
\usepackage{url}            % simple URL typesetting
\usepackage{booktabs}       % professional-quality tables
\usepackage{amsfonts}       % blackboard math symbols
\usepackage{nicefrac}       % compact symbols for 1/2, etc.
\usepackage{microtype}      % microtypography
\usepackage{xcolor}         % colors

\usepackage{algorithm}
\usepackage{algpseudocode}
\usepackage{graphicx}
\usepackage{subfigure}
\usepackage{amsmath, amssymb, amsthm}
\usepackage{bm}
\usepackage{enumitem}
\usepackage{titlesec}
\titlespacing*{\paragraph}{0pt}{0.5em}{0.5em}

\newtheorem{theorem}{Theorem}
\newtheorem{proposition}{Proposition}
\newtheorem{lemma}{Lemma}

\theoremstyle{remark}

\newcommand{\xb}{\mathbf{x}}

\newcommand{\ub}{\mathbf{u}}
\newcommand{\vb}{\mathbf{v}}
\newcommand{\qb}{\mathbf{q}}
\def\ba{\begin{aligned}}
\def\ea{\end{aligned}}

\title{FLIP: Fast and Accurate Global Lipschitz Estimation for Large Feedforward Networks}

\author{%
  Hongbo Chen \\
  Independent Researcher\\
  Wenchang, Hainan 571300, China \\
  \texttt{hongboc616@gmail.com} \\
  \And
  Zihao Ren \\
  The College of Control Science and Engineering \\
  Zhejiang University \\
  \texttt{zhren2000@zju.edu.cn} \\
}

\begin{document}

\maketitle

\begin{abstract}
  The Lipschitz constant of neural networks is widely used in robustness, control, generalization bounds, and training stability. As modern neural networks continue to scale, existing methods for Lipschitz estimation are either very time-consuming or overly loose. In this work, we focus on both fast and accurate Lipschitz estimation for large feedforward neural networks. We first reformulate the well-known semidefinite program (SDP) framework into an explicit recursive form, and introduce a key theoretical result, bound backpropagation: the SDP objective has upper and lower bounds that can be propagated backward along the recursive computation graph and depend only on partial variables. Leveraging this property, we decompose the original SDP into a sequence of small subproblems, each minimizing a combination of upper and lower bounds over partial variables. We prove that each subproblem is one-dimensional and convex, enabling fast solution via the secant method. Finally, we present the full FLIP algorithm and its complexity, yielding fast and tight Lipschitz estimation for large feedforward networks. Experiments on both randomly generated and trained networks show that FLIP improves speed and tightness by several orders of magnitude over prior methods, giving the tightest Lipschitz estimates for 100M-parameter networks in seconds. Our code is available at: \url{https://github.com/hongboc616/FLIP}.
\end{abstract}

\section{Introduction}

The global Lipschitz constant of a neural network quantifies its maximum output effect to input perturbations. It is widely used in many areas, such as providing robustness certificates \cite{szegedy2013intriguing,fazlyab2020safety}; ensuring the stability of neural network controllers in deep reinforcement learning \cite{aswani2013provably,yin2021stability,brunke2022safe}; deriving generalization bounds and distribution shift theory \cite{bartlett2017spectrally,redko2017theoretical,chen2026general}; and bounding gradient norms to improve training stability \cite{arjovsky2017wasserstein,miyato2018spectral,gouk2021regularisation}. Since exact estimation of the global Lipschitz constant has been shown to be NP-hard \cite{virmaux2018lipschitz}, existing studies focus on estimating tight upper bounds, including SeqLip based on heuristic optimization \cite{virmaux2018lipschitz} and the semidefinite program (SDP) framework LipSDP \cite{fazlyab2019efficient}.

Large neural networks are now widely used, yet estimating tight Lipschitz upper bounds for them remains challenging. On the one hand, methods such as LipSDP have high time complexity \cite{xu2024eclipse}, making Lipschitz estimation extremely time-consuming as the number of parameters grows. On the other hand, faster methods, such as the product of layerwise spectral norms (the naive upper bound) or ECLipsE-fast \cite{xu2024eclipse}, often yield loose bounds because large neural networks are highly complex. These two challenges make it difficult for researchers to estimate and apply Lipschitz constants for large neural networks in broad applications.

In this paper, we focus on fast and tight global Lipschitz estimation for large feedforward neural networks. We first apply the Schur complement to the diagonal blocks of the large matrix in the SDP framework, reformulating it into an explicit recursive form. We then propose a key theoretical result on this form, bound backpropagation: the SDP objective has upper and lower bounds determined by partial variables, and the bounds can be propagated backward layer by layer along the recursive computation graph. These upper and lower bounds respectively characterize sufficient and necessary conditions for minimizing the SDP objective. Leveraging this result, we decompose the original SDP into a sequence of small subproblems, and each subproblem optimizes a combination of upper and lower bounds over partial variables. We prove that each subproblem is a simple one-dimensional convex optimization, which can be efficiently solved by the secant method. Finally, we propose FLIP, a fast Lipschitz estimation algorithm, whose time complexity approaches the naive upper bound and is much lower than the original SDP, while producing Lipschitz estimates even tighter than prior methods. We compare FLIP with prior methods on both randomly generated and SVHN-trained neural networks, at medium and large scales. FLIP achieves the tightest Lipschitz bounds while improving speed by several orders of magnitude, computing the Lipschitz estimates for 100M-parameter neural networks in just a few seconds. In summary, our contributions are as follows:

\begin{itemize}[leftmargin=1.3em]
\item We convert the SDP framework into an explicit recursive form, and then prove an interesting result: the SDP objective has a sequence of upper and lower bounds, which can be propagated backward along the recursive computation graph and depend only on partial variables.
\item By this theory, we decompose SDP into many small subproblems, prove each subproblem convex, and solve it efficiently via the secant method. We further propose the FLIP algorithm with low time complexity, enabling fast and accurate Lipschitz estimation for large feedforward networks.
\item We evaluate FLIP on both randomly generated and trained large neural networks, showing that FLIP improves speed and tightness over other methods by several orders of magnitude and estimates the tightest Lipschitz bound for 100M-parameter neural networks in seconds.
\end{itemize}

% \paragraph{Notations} 

% the subdifferential of $f$ at a point $\xb$ is defined as
% \[
% \partial f(\xb) = \left\{ \zb \in \mathbb{R}^n\; | \;f(\mathbf{y}) \ge f(\xb) +  \zb^\top (\mathbf{y} - \xb), \ \forall \mathbf{y} \in \mathbb{R}^n \right\}.
% \]

\section{Preliminaries}

\subsection{Problem Statement}

Consider an $l$-hidden-layer feedforward neural network $f:\mathbb{R}^{n_0} \rightarrow \mathbb{R}^{n_{l+1}}$ defined as:
\begin{equation}
\label{eq:NN}
\mathbf{x}_0 = \mathbf{x},\quad \mathbf{x}_{i+1} = \sigma( W_{i} \mathbf{x}_{i}+b_i)\;\;\text{for}\;\;i = 0, \dots, l-1,\quad f(\mathbf{x})=W_{l} \mathbf{x}_{l}+b_l,
\end{equation}
where $\mathbf{x} \in \mathbb{R}^{n_0}$ denotes the input, $W_{i} \in \mathbb{R}^{n_{i+1} \times n_{i}}$ and $b_i \in \mathbb{R}^{n_{i+1}}$ are the weight matrix and bias vector of the $i$-th hidden layer. $f(\mathbf{x}) = W_l \mathbf{x}_l + b_l$ denotes the output layer, and $\sigma: \mathbb{R}^{n_i} \to \mathbb{R}^{n_i}$ is the element-wise activation function. The global Lipschitz constant of $f$ is defined as the smallest $L \ge 0$ such that
$\|f(\mathbf{x}) - f(\mathbf{y})\|_2 \le L \|\mathbf{x} - \mathbf{y}\|_2$ for any $\mathbf{x}, \mathbf{y} \in \mathbb{R}^{n_0}$. 

Computing the exact Lipschitz constant of a neural network is NP-hard \cite{virmaux2018lipschitz}. In line with many existing studies \cite{virmaux2018lipschitz,fazlyab2019efficient,xu2024eclipse,wang2024scalability}, our goal is to estimate a tight upper bound on the Lipschitz constant.

\paragraph{The Naive Upper Bound} The simplest Lipschitz upper bound is the product of the spectral norms of all weight matrices,
$L_{\text{naive}} = \prod_i \|W_i\|_2$. Since computing the spectral norm of an $n$-dimensional square matrix costs $O(n^3)$, for a neural network with $l$ hidden layers, width $n$, and output dimension $d$, the bound has time complexity $O(ln^3+d^3)$. In terms of tightness, since this method ignores inter-layer interactions, the resulting bound is often very loose.

\subsection{SDP Framework}

% In this paper, it is obtained that for activation functions satisfying
% \[
% 0 \le \frac{\sigma(u)}{u} \le 1, \quad \forall u \in \mathbb{R},
% \]
% which includes commonly used functions such as ReLU, $\tanh$, and sigmoid, the following quadratic constraint holds for any $\mathbf{x} \in \mathbb{R}^n$ and any diagonal matrix $T \succeq 0$,
% \[
% \begin{bmatrix}
% \mathbf{x} \\
% \sigma(\mathbf{x})
% \end{bmatrix}^\top
% \begin{bmatrix}
% 0 & -T \\
% -T & 2T
% \end{bmatrix}
% \begin{bmatrix}
% \mathbf{x} \\
% \sigma(\mathbf{x})
% \end{bmatrix} \ge 0.
% \]

A well-known framework for bounding Lipschitz constant is LipSDP \cite{fazlyab2019efficient}, whose expanded form is:
\begin{theorem}[LipSDP] 
\label{thm:sdp}
Consider a network described by \eqref{eq:NN}. Suppose the activation function satisfies $0\!\le\!\frac{\sigma(x)-\sigma(y)}{x-y}\!\le\!1, \forall x,y\!\in\! \mathbb{R}$, if there exist positive diagonal matrices $\{T_i\}_{i=1}^l$ and $L\!\geq\!0$ satisfying

% \[
% M(L, T): = 
% -\begin{bmatrix}
% M_1 \\ M_2
% \end{bmatrix}^\top 
% \begin{bmatrix}
% -2\alpha\beta T & (\alpha+\beta)T \\
% (\alpha+\beta)T & -2T
% \end{bmatrix}
% \begin{bmatrix}
% M_1 \\M_2
% \end{bmatrix}
% -
% \begin{bmatrix}
% -L^2 I_{n_0} & 0 & \cdots & 0 \\
% 0 & 0 & \cdots & 0 \\
% \vdots & \vdots & \ddots & \vdots \\
% 0 & 0 & \cdots & (W_l)^\top W_l
% \end{bmatrix}
% \succeq 0,
% \]
% where 
% \[
% \Mb_1 = \begin{bmatrix}
% \Wb_0 & 0 & \cdots & 0 \\
% 0 & \Wb_1 & \cdots & 0 \\
% \vdots & \vdots & \ddots & \vdots \\
% 0 & 0 & \cdots & \Wb_{l-1}
% \end{bmatrix}, \quad
% \Mb_2 = \begin{bmatrix}
% 0 & \Ib_{n_1} & 0 & \cdots & 0 \\
% 0 & 0 & \Ib_{n_2} & \cdots & 0 \\
% \vdots & \vdots & \vdots & \ddots & \vdots \\
% 0 & 0 & 0 & \cdots & \Ib_{n_l}
% \end{bmatrix}, \quad T = \begin{bmatrix}
%  T_{1} & 0 & \cdots & 0 \\
%  0 & T_{2} & \cdots & 0 \\
%  \vdots & \vdots & \ddots & \vdots \\
% 0 & 0 & \cdots & T_{l}
% \end{bmatrix}
% \]
\vspace{-1em}
\[
\label{eq:BigM}
\begingroup
\setlength{\arraycolsep}{2.3pt}
\renewcommand{\arraystretch}{0.95}
M(L,\!\{T_i\})\!:=\!\! 
\begin{bmatrix}
L^2 I & -W_0^\top T_1 & 0 & \cdots & 0 & 0 & 0 \\
-T_1 W_0 & 2T_1 & -W_1^\top T_2 & \cdots & 0 & 0 & 0 \\
0 & -T_2 W_1 & 2T_2 & \cdots & 0 & 0 & 0 \\
\vdots & \vdots & \vdots & \ddots & \vdots & \vdots & \vdots \\
0 & 0 & 0 & \cdots & 2T_{l-2} & -W_{l-2}^\top T_{l-1} & 0 \\
0 & 0 & 0 & \cdots & -T_{l-1}W_{l-2} & 2T_{l-1} & -W_{l-1}^\top T_{l} \\
0 & 0 & 0 & \cdots & 0 & -T_{l}W_{l-1} & 2T_{l}-W_{l}^\top W_{l}
\end{bmatrix}
\!\!\succeq\!0,
\endgroup
\]
then the Lipschitz constant of \eqref{eq:NN} has an upper bound $L$. The tightest upper bound can be obtained by solving the following semidefinite program (SDP):
\begin{equation}
\label{eq:SDP}
\min_{L\geq0,\;\{T_i\}}L^2 \quad \quad \mathrm{s.t.}\;\; M(L,\{T_i\}) \succeq 0.
\end{equation}
\end{theorem}

\paragraph{Remark}
The above SDP problem is commonly solved by interior-point methods. For a neural network with $l$ hidden layers and width $n$, the complexity of each interior-point iteration is $O(l^4 n^4)$ \cite{xu2024eclipse}. If the method takes $K_{\mathrm{SDP}}$ iterations, the overall time complexity is $O(K_{\mathrm{SDP}} l^4 n^4)$, which grows rapidly with both network depth and width. Consequently, directly solving this SDP becomes computationally expensive for modern large-scale neural networks. This motivates the development of more efficient algorithms for Lipschitz estimation.

\section{Main Result}

In this section, we present a method for fast and accurate Lipschitz estimation.
Section \ref{sec.expl} reformulates SDP into an explicit recursive form. Section \ref{subsec:BBP} derives the following bound backpropagation theory and the FLIP algorithm. Section \ref{sec.solv} solves the resulting subproblem and analyzes the complexity.

\subsection{From the Implicit SDP to an Explicit Recursive Form}
\label{sec.expl}

In the original SDP \eqref{eq:SDP}, objective $L^2$ depends implicitly on $\{T_i\}$. We show that $L^2$ can be reformulated into an explicit recursive form using $\{T_i\}$ and $\{W_i\}$. Since the case $L\!=\!0$ corresponds to a neural network with constant outputs and is therefore trivial, we assume $L\!>\!0$ without loss of generality.

\begin{lemma}[Decoupling $L$ and $\{T_i\}$]
\label{lem:sdp-sdp2}
Define $T_i' = \frac{T_i}{L^2}$ for $i = 1, \dots, l$, Problem \eqref{eq:SDP} is equivalent to
\begin{equation}
\label{eq:SDP2}
\min_{L\geq0,\;\{T_i'\}} L^2 \quad\quad
\mathrm{s.t.} 
\begin{bmatrix}
L^2 H\bigl(\{T_i'\}\bigr) & \tilde{W}_l^\top \\
\tilde{W}_l & I
\end{bmatrix}
\succeq 0,
\end{equation}
where $\{T'_i\}_{i=1}^l$ are positive diagonal matrices and $H(\{T_i'\})$ is defined as
\[
\begingroup
\setlength{\arraycolsep}{1.5pt}
\renewcommand{\arraystretch}{1.1}
H\bigl(\{T_i'\}\bigr) =
\begin{bmatrix}
I & -W_0^\top T_1' & 0 & \cdots & 0 \\
-T_1' W_0 & 2T_1' & -W_1^\top T_2' & \cdots & 0 \\
0 & -T_2' W_1 & 2T_2' & \ddots & \vdots \\
\vdots & \vdots & \ddots & \ddots & -W_{l-1}^\top T_l' \\
0 & 0 & \cdots & -T_l' W_{l-1} & 2T_l'
\end{bmatrix},
\;\;
\tilde{W}_l = \begin{bmatrix} 0 & \;\;W_l \end{bmatrix}.
\endgroup
\]
% \[
% \begingroup
% \setlength{\arraycolsep}{1.5pt}
% \renewcommand{\arraystretch}{1.1}
% H\bigl(\{T_i'\}\bigr) =
% \begin{bmatrix}
% I & -W_0^\top T_1' & \cdots & 0 \\
% -T_1' W_0 & 2T_1' & \cdots & 0 \\
% \vdots & \vdots & \ddots & -W_{l-1}^\top T_l' \\
% 0 & 0 & -T_l' W_{l-1} & 2T_l'
% \end{bmatrix},
% \;\;
% \tilde{W}_l = \begin{bmatrix} 0 & \;\;W_l \end{bmatrix}.
% \endgroup
% \]
\end{lemma}

The following lemma characterizes the feasibility of Problem \eqref{eq:SDP2} in terms of $H(\{T_i'\})$.

\begin{lemma}[Feasibility of SDP]
\label{lem:Handsdp}
Consider Problem \eqref{eq:SDP2}, given a fixed $\{T_i'\}$, then:
\begin{itemize}
\item[(i)] If $H(\{T_i'\}) \succ 0$, the optimal $L$ exists and admits a closed-form expression in $\{T_i'\}$.
\item[(ii)] If $H(\{T_i'\}) \succeq 0$ is singular, there is no solution in the general case.
\item[(iii)] If $H(\{T_i'\}) \not\succeq 0$, the problem is infeasible.
\end{itemize}
\end{lemma}

 {\em Proof of Lemma \ref{lem:Handsdp}(i)}: Since $H\left( \left\{ T_i' \right\} \right) \succ0$, each diagonal block satisfies $T_{i}'\succ0$. Applying the Schur complement (\ref{sec:SchurC}) sequentially to the diagonal blocks of $H$, and let the first diagonal block in the upper-left corner be $C_i^{-1}$, $C_0=I$. Let $B_i=W_iC_iW_i^\top$, we have
\begin{equation}
\begingroup
\setlength{\jot}{0.5pt}
\begin{aligned} 
C_i &= \!\left( 2T_{i}'-T_{i}'W_{i-1}C_{i-1}W_{i-1}^{\top}T_{i}' \right) ^{-1}\!=\!\left( 2T_{i}'-T_{i}'B_{i-1}T_{i}' \right) ^{-1}\!=\!\frac{{T_{i}'}^{-1}}{2}\!+\!\frac{1}{4}\left( B_{i-1}^{-1}\!-\!\frac{T_{i}'}{2} \right) ^{-1} \\
&= \!\frac{1}{4}\Big(2{T_{i}'}^{-1}\!+\!B_{i-1}\!+\!B_{i-1}\!\left( 2{T_{i}'}^{-1}\!-\!B_{i-1} \right) ^{-1}\!B_{i-1}\Big)
\end{aligned}
\endgroup
\end{equation}
for $i=1,...,l$, where the last two steps use the Woodbury matrix identity (\ref{sec:Woodbury}). Since the Schur complement preserves positive semidefiniteness, the constraint of Problem \eqref{eq:SDP2} reduces to
\[
\begingroup
\setlength{\arraycolsep}{1.6pt}
\renewcommand{\arraystretch}{1.1}
\begin{bmatrix} 
L^2\!H\!\left( \left\{ T_{i}' \right\} \right) & \tilde{W}_{l}^{\top} \\
\tilde{W}_{l} & I
\end{bmatrix}\!\succeq\!0 
\Rightarrow
\begin{bmatrix} 
L^2 C_{l}^{-1} & W_{l}^{\top} \\
W_{l} & I
\end{bmatrix}\!\succeq\!0 
\Rightarrow
I-\frac{1}{L^2}W_{l} C_{l} W_{l}^{\top}\!\succeq\!0 
\Rightarrow
L^2\!\ge\!\| W_{l} C_{l} W_{l}^{\top} \|_2,
\endgroup
\]
where the first two inequalities are obtained by the Schur complement. Thus, when $H\left( \left\{ T_i' \right\} \right) \succ0$, Problem \eqref{eq:SDP2} admits a closed-form optimal solution,
$
L^\ast = \sqrt{\| W_{l} C_{l} W_{l}^{\top} \|_2}.
$ \hfill $\square$

\paragraph{Remark} Lemma \ref{lem:Handsdp}(i) shows that, for any $\{T_i'\}$ with $H(\{T_i'\})\succ 0$, the optimal $L$ admits an explicit recursive expression
using $\{T_i'\}$ and $\{W_i\}$. Lemma~\ref{lem:Handsdp}(ii)--(iii) shows that almost all feasible solutions of Problem \eqref{eq:SDP2} satisfy $H(\{T_i'\})\succ 0$. And the following lemma gives an equivalent condition for $H(\{T_i'\})\succ 0$ in the recursive form.

%像Preliminaries一样，缩减Lemma2,3及整个method各处的占行，能写到和文字一行的次要公式就不要换行，能把公式放到同一行就不要两行，能删几个词就不要拐到下一行出头。会议篇幅有限，正文篇幅不能太空，保证足够的信息量。

\begin{lemma}[Equivalent Condition]
\label{lem:HandB}
$H(\{T_i'\}) \succ 0$ if and only if \;$2T_i'^{-1} - B_{i-1} \succ 0$ for $i = 1, \dots, l$.
\end{lemma}

Combining Lemmas \ref{lem:sdp-sdp2}, \ref{lem:Handsdp}, and \ref{lem:HandB}, we obtain the following explicit recursive form.
\begin{theorem}[Explicit Recursive Form for SDP Framework]
\label{thm:rec}
Define reparameterized variables $A_i=2T_i'^{-1}$ for $i = 1, \dots, l$, $\{A_i\}^l_{i=1}$ are positive diagonal matrices. Without loss of generality, Problem \eqref{eq:SDP} is equivalent to
% \begin{equation}
% \label{eq:recur}
% \begin{aligned}
% \min_{\{A_i\}_{i=1}^l} L^2 = \left\| W_{l} C_{l} W_{l}^{\top} \right\|_2
% \quad \quad \mathrm{s.t.} \quad
% & C_0 = I, \\
% & B_{i-1} = W_{i-1} C_{i-1} W_{i-1}^{\top}, \\
% & C_i = \frac{1}{4} A_i + \frac{1}{4} B_{i-1} + \frac{1}{4} B_{i-1} \left( A_i - B_{i-1} \right)^{-1} B_{i-1}, \\
% & A_i - B_{i-1} \succ 0, \quad i = 1, \dots, l.
% \end{aligned}
% \end{equation}
\begin{equation}
\label{eq:recur}
\begin{array}{c@{}c}
\vcenter{\hbox{$
\begin{aligned}
\min_{\{A_i\}_{i=1}^l}
& L^2 = \left\| W_l C_l W_l^{\top} \right\|_2 \quad \mathrm{s.t.}
\end{aligned}
$}}
&
\vcenter{\hbox{$
\begin{aligned}
& C_0 = I, \\
& B_{i-1} = W_{i-1} C_{i-1} W_{i-1}^{\top}, \\
& C_i = \frac{1}{4} A_i + \frac{1}{4} B_{i-1}
+ \frac{1}{4} B_{i-1} \left( A_i - B_{i-1} \right)^{-1} B_{i-1}, \\
& A_i - B_{i-1} \succ 0, \quad i = 1,\dots,l.
\end{aligned}
$}}
\end{array}
\end{equation}
\end{theorem}

\begin{figure}[t]
\centering
\includegraphics[width=0.9\linewidth]{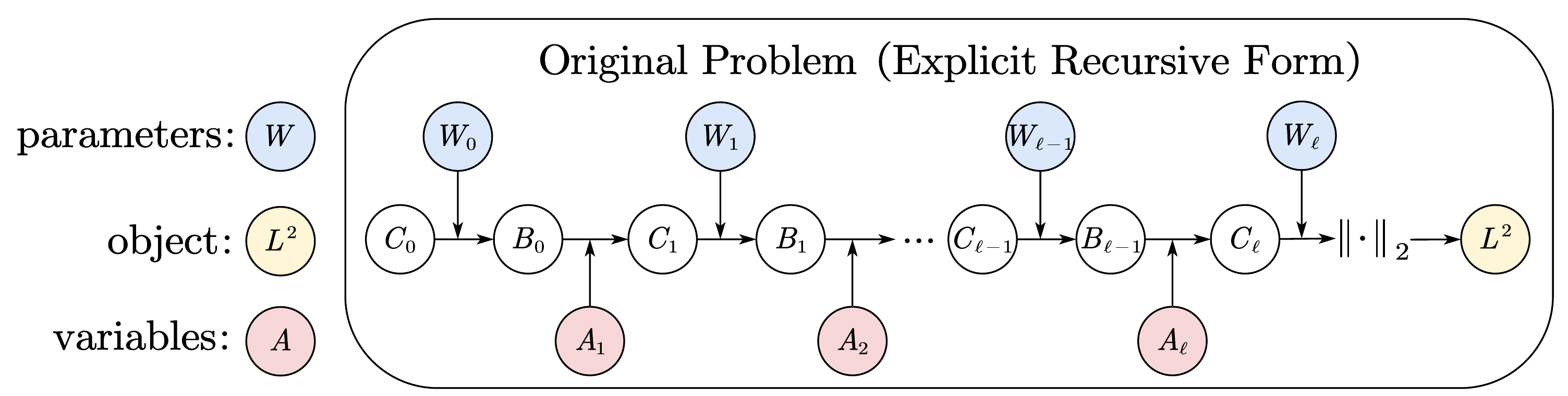}
\caption{Computation graph for explicit recursive form \eqref{eq:recur} of SDP framework.}
\label{fig:recur}
\end{figure}

\paragraph{Remark} Theorem \ref{thm:rec} transforms the original SDP \eqref{eq:SDP} into an explicit recursive optimization problem. Each variable $A_i$ influences the final objective $L^2$ through the forward recursion of $(C_i, B_i)$ across layers, as illustrated in computation graph (Fig.~\ref{fig:recur}).

\subsection{Bound backpropagation}
\label{subsec:BBP}

For Theorem \ref{thm:rec}, objective $L^2$ depends on all variables $\{A_i\}$. In this subsection, we derive a sequence of upper and lower bounds on the objective, each depending only on partial variables, enabling sequential optimization for each $A_i$. This leads to the FLIP algorithm for fast Lipschitz estimation.

In the explicit recursive form \eqref{eq:recur}, the main complexity lies in the mapping $(A_i,B_{i-1})\mapsto C_i$. The following lemma characterizes this mapping.

\begin{lemma}
\label{lem:aux1}
Let $B$ be a fixed nonzero positive semidefinite matrix and variable $A$ be a diagonal matrix satisfying $A-B\succ 0$. Define $F(A,B):=A+B(A-B)^{-1}B$, the following properties hold:
\begin{itemize}[leftmargin=3em]
    \item [(i)] Upper bound:
    $
    \min\limits_{A-B\succ 0}\|F(A,B)\|_2 \le 3\|B\|_2.
    $
    \item [(ii)] For any matrix $W$, lower bound:
    $
    \min\limits_{A-B\succ0}\!\left\|WF(A,B)W^\top\!+\!WBW^\top\right\|_2\!\ge\!4\|WBW^\top\|_2$.
\end{itemize}
\end{lemma}

By Lemma \ref{lem:aux1}(ii), we derive a sequence of lower bounds on the objective of recursive form \eqref{eq:recur}:

\begin{theorem}[Lower Bound Backpropagation]
\label{thm:lowbound}
Objective of \eqref{eq:recur} admits a sequence of lower bounds:
\begin{equation}
\min_{\{A_i,i\le l\}} \left\| W_{l} C_{l} W_{l}^\top \right\|_2
\;\ge\;
\min_{\{A_i,\, i \le l-1\}} \Phi_{l-1}^{\mathrm{low}}(C_{l-1})
\;\ge\;
...
\;\ge\;
\min_{\{A_i,\, i \le l-z\}} \Phi_{l-z}^{\mathrm{low}}(C_{l-z}),   
\end{equation}
where $z=1,\dots,l-1$, $\Phi_{l-z}^{\mathrm{low}}(C_{l-z})
:= \left\| \Omega_{l-z}
C_{l-z}
\Omega_{l-z}^\top \right\|_2$, involving only partial variables $\{A_i,i\le l-z\}$ and $\Omega_{i} := \prod_{k=i}^{l} W_{k}$ for $i=1,\dots,l$.
\end{theorem}

{\em Proof of Theorem \ref{thm:lowbound}}: We have
\[
\label{eq:lower}
\begin{aligned}
&\min_{\{A_i,i\le l\}}
\|W_l C_l W_l^\top\|_2 
 =\  \underset{\left\{ A_i,i\le l-1\right\}}{\min}\;\underset{A_{l}\succ B_{l -1}}{\min}\frac{1}{4}\| W_l F\left( A_{l},B_{l -1} \right) W_l^\top+W_lB_{l -1}W_l^\top\|_2 \\  
\geq &
\min_{\{A_i,i\le l-1\}}
\|W_l B_{l-1}W_l^\top\|_2 
=\min_{\{A_i,i\le l-1\}}
\|\Omega_{l-1} C_{l-1}\Omega_{l-1}^\top\|_2 \\
\geq &
\min_{\{A_i,\;i\le l-z\}}
\|\Omega_{l-z}
C_{l-z}
\Omega_{l-z}^\top\|_2 
=\min_{\{A_i,\;i\le l-z\}} \Phi_{l-z}^{\mathrm{low}}(C_{l-z}).
\end{aligned} 
\] 
Starting from the original objective, we repeatedly apply Lemma \ref{lem:aux1}(ii) to obtain lower bounds. The bound over the first $l\!-\!z\!-\!1$ variables is obtained from the bound over the first $l-z$ variables. As $z$ increases to $l-1$, the lower bound decreases to $\min_{\{A_i,\, i \le 1\}} \Phi_{1}^{\mathrm{low}}(C_{1})$, which only involves first variable $A_1$. This completes the proof. \hfill $\square$

Similarly, by Lemma \ref{lem:aux1}(i), we derive a sequence of upper bounds:
\begin{theorem}[Upper Bound Backpropagation]
\label{thm:upbound}
Objective of \eqref{eq:recur} admits a sequence of upper bounds:
\begin{equation}
\min_{\{A_i,i\le l\}} \left\| W_{l} C_{l} W_{l}^\top \right\|_2
\;\le\;
\min_{\{A_i,\, i \le l-1\}} \Phi_{l-1}^{\mathrm{up}}(C_{l-1})
\;\le\;
...
\;\le\;
\min_{\{A_i,\, i \le l-z\}} \Phi_{l-z}^{\mathrm{up}}(C_{l-z}),   
\end{equation}
where $z=1,\dots,l-1$, $\Phi_{l-z}^{\mathrm{up}}(C_{l-z})= \left(1-\left(\frac{1}{4}\right)^z\right)
s_{l-z}\|C_{l-z}\|_2
+ \left(\frac{1}{4}\right)^z
\Phi_{l-z}^{\mathrm{low}}(C_{l-z})$, involving only partial variables $\{A_i,i\le l-z\}$ and $s_{i} := \prod_{k=i}^{l}\| W_{k}\|_2^{2}$.
\end{theorem}

\paragraph{Remark} Theorems \ref{thm:lowbound} and \ref{thm:upbound} characterize lower and upper bounds of the objective using only the first $l\!-\!z$ decision variables $\{A_i,i\le l-z\}$. Leveraging the recursive structure in \eqref{eq:recur}, an important observation emerges: the bounds of the objective are progressively derived from downstream to upstream along the recursive computational graph. We refer to this phenomenon as \emph{bound backpropagation}. 

\begin{figure}[t]
\centering
\includegraphics[width=0.9\linewidth]{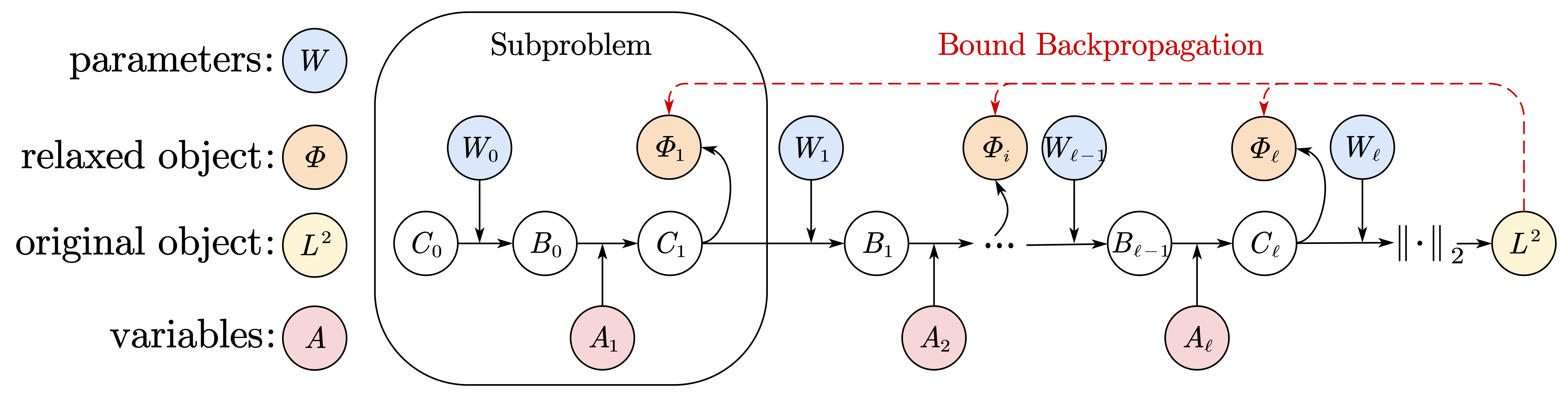}
\caption{Computation graph for FLIP algorithm \ref{alg:FLIP}.}
\label{fig:alg1}
\end{figure}

Bound backpropagation provides lower and upper bounds depending only on partial variables, enabling us to decompose the recursive problem into small subproblems and solve it efficiently.

\paragraph{Subproblem Decomposition} On partial variable $\{A_i\}_{i=1}^{l-z}$, lower bound $\min_{\{A_i,\, i\;\le\;l-z\}} \Phi_{l-z}^{\mathrm{low}}$ and upper bound $\min_{\{A_i,\, i \le l-z\}} \Phi_{l-z}^{\mathrm{up}}$ represent the necessary and sufficient conditions for minimizing the objective of \eqref{eq:recur} respectively. We define the combination of $\Phi_{l-z}^{\mathrm{low}}$ and $\Phi_{l-z}^{\mathrm{up}}$ as the relaxed objective:
\begin{equation}
\label{eq:phi}
\begin{aligned}
\Phi_{l-z}^{\mathrm{comb}}(C_{l-z})
&:= (1-\gamma)\Phi_{l-z}^{\mathrm{low}}(C_{l-z})
+ \gamma\;\Phi_{l-z}^{\mathrm{up}}(C_{l-z}) \\
&= \gamma\left(1-\left(\frac{1}{4}\right)^z\right)
s_{l-z}\|C_{l-z}\|_2 + \left(1-\gamma+\gamma\left(\frac{1}{4}\right)^z\right)
\left\|\Omega_{l-z}
C_{l-z}
\Omega_{l-z}^\top\right\|_2.
\end{aligned}
\end{equation}
Here, the constant $0\le\gamma\le1$ balances the necessity and sufficiency of minimizing the original objective. 
However, the coefficient $s_i=\prod_{k=i}^l\|W_k\|_2^2$ may substantially overweight $\|C_{l-z}\|_2$ as the depth increases, causing the first term to dominate
the relaxed objective. To balance the contributions of the two terms, we calibrate their spectral scales by replacing scalar $s_i$ with $\widetilde{s}_i:=\left\|\prod_{k=i}^lW_k\right\|_2^2=\|\Omega_i\|_2^2$, thereby yielding the (balanced) relaxed objective $\Phi_{l-z}(C_{l-z})$.
Since each relaxed objective $\Phi_{l-z}(C_{l-z})$ depends only on partial variables such as $A_{l-z}$, we can solve a sequence of smaller subproblems. Thus, the explicit recursive form \eqref{eq:recur} is decomposed into small subproblems, each optimizing positive diagonal matrix $A_{l-z}$ with $\Phi_{l-z}(C_{l-z})$ as the relaxed objective:
\begin{equation}
\label{eq:subpro}
\begin{aligned}
\min_{A_{l-z}- B_{l-z-1}\succ 0} &\Phi_{l-z}(C_{l-z})\\
\mathrm{s.t.}\ &C_{l-z}=
\frac{1}{4}A_{l-z}+\frac{1}{4}B_{l-z-1}
+\frac{1}{4}B_{l-z-1}(A_{l-z}-B_{l-z-1})^{-1}B_{l-z-1}.
\end{aligned}
\end{equation}
As shown in Fig. \ref{fig:alg1}, along the recursive process, the subproblems provide a fast sequential solution for $A_1,\dots,A_l$. Since the objective of each subproblem is induced by upper and lower bounds of the objective in the recursive problem~\eqref{eq:recur}, minimizing these subproblems still drives the original objective $L^2 = \| W_l C_l W_l^{\top}\|_2$ to a low value. 

Here, we present the FLIP algorithm \ref{alg:FLIP}, which efficiently computes a global Lipschitz estimate for the given network weights. \textsc{SubSolver} solves each subproblem \eqref{eq:subpro}, as detailed in the next subsection.

\begin{algorithm}[htb]
\caption{FLIP: Fast computation of the global Lipschitz constant}
\label{alg:FLIP}
\begin{algorithmic}[1]
\State {\bf Input} network weights $\{W_i\}_{i=0}^{l}$
\State Compute $\Omega_i=\prod_{k=i}^{l} W_{k}$ and $\widetilde{s}_i=\|\Omega_i\|_2^2$ for $i=1,\dots,l$
\State $\widehat C_0 \gets I_{n_0}$
\For{$i = 1$ to $l$}
    \State $\widehat B_{i-1} \gets W_{i-1} \widehat C_{i-1} W_{i-1}^\top$
    \State $A_i^\ast=\textsc{SubSolver}(\widehat B_{i-1},\Omega_i,\widetilde{s}_i,i)$ (Algorithm \ref{alg:secant} in the subsequent subsection)
    
    \State $\widehat C_i \gets \frac{1}{4}A_i^\ast + \frac{1}{4}\widehat B_{i-1}(A_i^\ast -\widehat B_{i-1})^{-1}\widehat B_{i-1} + \frac{1}{4}\widehat B_{i-1}$
\EndFor
\State $L_{\mathrm{FLIP}}^2 \gets \| W_l \widehat C_l W_l^\top \|_2$
\State \textbf{return} $\widehat L=\sqrt{L_{\mathrm{FLIP}}^2}$
\end{algorithmic}
\label{alg:final}
\end{algorithm}

As FLIP approximates the original LipSDP by sequentially
solving the relaxed subproblems, we provide the following theory to show that its suboptimality can be bounded a posteriori.

\begin{theorem}[Suboptimality Bound]
\label{thm:sub_bound}
Let $L_{\mathrm{LipSDP}}^2$ and $L_{\mathrm{FLIP}}^2$ denote the objective values attained by LipSDP and FLIP, respectively, under the same parameterization, with FLIP producing intermediate results $\{\widehat C_i\}_{i=1}^l$.
Define the sandwich gap
$\Delta_i(C_i):=\Phi_i^{\mathrm{up}}(C_i)
-\Phi_i^{\mathrm{low}}(C_i)\geq 0$, as long as $\Omega_i\neq0$ for all $i$, 
we have
\begin{equation}
0 \leq L_{\mathrm{FLIP}}^2
-L_{\mathrm{LipSDP}}^2
\leq \sum_{i=1}^l
\left[
(1-\gamma)\Delta_i(\widehat C_i)
+\gamma\Delta_i(C_i^{\mathrm{low}})
\right],
\end{equation}
where $C_i^{\mathrm{low}}$ minimize
$\Phi_i^{\mathrm{low}}$ over the feasible set with the preceding result $\widehat C_{i-1}$.
\end{theorem}

\paragraph{Remark} This theory shows that the gap between the FLIP result and the original LipSDP optimum is guaranteed. The condition $\Omega_i=\prod_{k=i}^{l} W_{k}\neq0$ is trivial and holds in the general case. Each sandwich gap $\Delta_i$ controls the maximum error introduced by the approximation of the corresponding FLIP subproblem. And the overall suboptimality of FLIP is bounded by the accumulated sandwich gaps. This bound further guarantees the reliability of FLIP’s results.

\subsection{Solving the Subproblem}
\label{sec.solv}
In this subsection, we focus on solving the subproblems in \eqref{eq:subpro} and derive the complexity of FLIP.
We first simplify the notation by letting $\eta := \gamma\big(1 - \left(\frac{1}{4}\right)^{l-i}\big)\in\![0,1)$. Moreover, we further assume $A = aI$ for some scalar $a \in \mathbb{R}$, corresponding to the LipSDP-Layer setting \cite{fazlyab2019efficient}.

Under these simplifications, the problem in \eqref{eq:subpro} is equivalently reformulated as
\begin{equation}
\label{eq:simple}
\begin{aligned}
\min_{a \in \mathbb{R}}\quad &J(a) = \eta s \| C\|_2 + (1 - \eta)\| \Omega C \Omega^\top\|_2 \\
\text{s.t.} \quad &C = \frac{1}{4} a I + \frac{1}{4} B(a I - B)^{-1}B + \frac{1}{4} B, \quad a I \succ B,
\end{aligned}
\end{equation}
Let $B\succeq 0$ have the eigen decomposition $B=V\Lambda V^\top$, and $\mathbf{u}_{\max}$ denotes its leading eigenvector. We first establish the following result regarding the well-posedness of \eqref{eq:simple}.

\begin{theorem}[Well-posedness of Subproblem]
\label{thm:con}
Problem \eqref{eq:simple} is a convex optimization problem with nonempty feasible set. As long as $\Omega\mathbf{u}_{\max}\neq0$, the optimal solution is attainable.
\end{theorem}

As the condition $\Omega\mathbf{u}_{\max}\neq0$ holds almost surely, theorem \ref{thm:con} guarantees the existence of at least one optimal solution in general. Since \( J(a) \) is nonsmooth due to the involvement of the spectral norm, we next analyze the subdifferential structure of the objective function, denoted \( \partial J(a) \). The expression for \( \partial J(a) \) is given in the following proposition.

\begin{proposition}[Subdifferential Expression]
\label{pro:pJ}
   The subdifferential of Problem \eqref{eq:simple} at $\alpha$ is given by:
\begin{equation}
\label{eq:parJ}
\begin{aligned}
\partial J(a)
=& \frac{\eta s}{4}\left(1-\frac{\lambda_{\max}^2}{(a-\lambda_{\max})^2}\right) \\
+ &\frac{1-\eta}{4}\operatorname{conv}\Bigg\{\sum_j [\qb]_j^2 \left(1\!-\!\frac{\lambda_j^2}{(a-\lambda_j)^2}\right)
\Big|\;
\qb = V^\top\Omega^\top \vb,\ \vb \in \mathcal{E}_{\max}(\Omega C \Omega^\top), \|\vb\|_2 = 1 \Bigg\},
\end{aligned}
\end{equation}
where 
$\operatorname{conv}(\mathcal{\cdot})$ denotes the  convex hull, $B = V\Lambda V^\top$, $\{\lambda_j\}$ are the eigenvalues of $\Lambda$, and $\lambda_{\max} := \max_j \lambda_j$. Moreover, $\mathcal{E}_{\max}(\cdot)$ denotes the eigenspace associated with the largest eigenvalue.
\end{proposition}

Since the problem \eqref{eq:simple} is convex, the first-order optimality condition implies that $\alpha^\ast$ is optimal if and only if $0\in\partial J(\alpha^\ast)$. The key properties of $\partial J(a)$ are summarized as follows.

\begin{proposition}[Monotonicity of $\partial J(a)$]
\label{thm:moni}
  The subdifferential \( \partial J(a) \) is monotone in the feasible region, i.e., for any two points \( a_1, a_2 \in \mathbb{R} \) in the feasible region and any \( g_1 \in \partial J(a_1), g_2 \in \partial J(a_2) \), it holds
$(g_1 - g_2)(a_1 - a_2) \geq 0.
$
\end{proposition}
\begin{theorem}[Bracketing Interval]
\label{thm:mono}
If $\Omega\mathbf{u}_{\max}\neq0$, there exist $a_{\rm low}, a_{\rm up} \in \mathbb{R}$ in the feasible region of Problem \eqref{eq:simple}, such that
$g \le 0$ for any $g \in \partial J(a_{\rm low})$ and $g \ge 0$ for any $g \in \partial J(a_{\rm up})$.
Specifically, 
\begin{itemize}[leftmargin=3em]
    \item [(i)] If $\eta>0$, $a_{\rm low}$ has a closed form \refstepcounter{equation}
\label{eq:alow}
$a_{\rm low} =
\lambda_{\max} + \frac{\lambda_{\max}}{\sqrt{1 + \frac{1-\eta}{\eta s}\|\Omega\|_2^2}}$. \hfill $(\theequation)$
    \item [(ii)] $a_{\rm up}$ has a closed form $a_{\rm up} = 2\lambda_{\max}$. 
\end{itemize}
\end{theorem}

\paragraph{Remark} Proposition~\ref{thm:moni} shows that
$\partial J(a)$ is monotone, and Theorem~\ref{thm:mono} gives the bracketing interval for $\partial J(a)$ with opposite signs. Hence the subproblem reduces to a one-dimensional monotone root-finding problem. When $\eta>0$, both endpoints of the bracket are available in closed form, so a secant step can be used to accelerate convergence. When $\eta=0$, the lower endpoint $a_{\rm low}$ exists but has no closed-form; we therefore start from the boundary value $a_{\rm low}=\lambda_{\max}$
and use bisection until a valid non-positive subdifferential is obtained. This leads to the subproblem solver, as summarized in Algorithm \ref{alg:secant}. \textsc{PickSub}$(a)$ denotes an arbitrary selection from the subdifferential defined in \eqref{eq:parJ}.

\begin{algorithm}[htb]
\caption{\textsc{SubSolver}: Subproblem Solver}
\label{alg:secant}
\begin{algorithmic}[1]
\State {\bf Input:} $B$, $\Omega$, $s$, $i$; default tolerance $\varepsilon=10^{-6}$, default $\gamma=0.1$
\State Compute $\eta= \gamma\big(1 - \left(\frac{1}{4}\right)^{l-i}\big)$ and the eigen decomposition $B = V\Lambda V^\top$
\State Set $a_{\mathrm{up}} \gets 2\lambda_{\max}$ and $g_{\mathrm{up}} \gets \textsc{PickSub}(a_{\mathrm{up}})$
\State \textbf{if} $\eta=0$ \textbf{then} $a_{\mathrm{low}}\gets \lambda_{\max}$, $g_{\mathrm{low}}\gets \textsc{Null}$; 
\textbf{else} $a_{\mathrm{low}}\gets \mathrm{Eq.} \eqref{eq:alow}$, $g_{\mathrm{low}}\gets \textsc{PickSub}(a_{\mathrm{low}})$

\While{$|a_{\mathrm{up}}-a_{\mathrm{low}}|>\varepsilon\lambda_{\max}$}
    \State \textbf{if} $g_{\mathrm{low}}\neq \textsc{Null}$ \textbf{then} 
    $a\gets\dfrac{a_{\mathrm{low}}g_{\mathrm{up}}-a_{\mathrm{up}}g_{\mathrm{low}}}{g_{\mathrm{up}}-g_{\mathrm{low}}}$; 
    \textbf{else} $a\gets\dfrac{a_{\mathrm{low}}+a_{\mathrm{up}}}{2}$
    \State $g\gets \textsc{PickSub}(a)$
    \State \textbf{if} $g\le 0$ \textbf{then} $a_{\mathrm{low}}\gets a$, $g_{\mathrm{low}}\gets g$; 
    \textbf{else} $a_{\mathrm{up}}\gets a$, $g_{\mathrm{up}}\gets g$
\EndWhile

\State $a^\star \gets \dfrac{a_{\mathrm{low}}+a_{\mathrm{up}}}{2}$; \textbf{return} $A^\ast=a^\star I$
\end{algorithmic}
\end{algorithm}

We now analyze the time complexity of the subproblem solver and the overall FLIP algorithm.

\begin{proposition}[Time Complexity]
For a neural network with $l$ hidden layers, width $n$, and output dimension $d$, 
the time complexities of solving each subproblem and of the overall FLIP algorithm are $O(n^3+Kd^3)$ and $O(ln^3+Kld^3)$ respectively. $K$ denotes the number of iterations of Algorithm~\ref{alg:secant}, which is at most logarithmic $O(\log(1/\varepsilon))$, where $\varepsilon$ is the tolerance of Algorithm~\ref{alg:secant}.
\end{proposition}

\paragraph{Remark} On neural networks of the same size, FLIP has a time complexity close to the naive upper bound, whose complexity is $O(ln^3+d^3)$. The complexity of FLIP is much lower than the original SDP framework, which reaches $O(K_{\mathrm{SDP}}l^4n^4)$. FLIP is also significantly faster than ECLipsE, an efficient improvement of the SDP framework with complexity $O(K_{\mathrm{ECLipsE}}ln^4)$ \cite{xu2024eclipse}. The low time complexity of FLIP makes it suitable for Lipschitz estimation of large neural networks. The significant improvement over existing methods is demonstrated in the following experiments.

\section{Experiments}

In this section, we conduct experiments on both randomly initialized and trained neural networks to evaluate the tightness and computational efficiency of FLIP and other methods.

\paragraph{Baselines}
We compared FLIP with seven existing methods: the naive upper bound 
$
L_{\text{naive}} = \prod_{i=0}^l \|W_i\|_2,
$ 
SeqLip \cite{virmaux2018lipschitz}, LipSDP-layer and LipSDP-neuron \cite{fazlyab2019efficient}, ECLipsE and ECLipsE-fast \cite{xu2024eclipse}, and LipDiff \cite{wang2024scalability}. Most of these methods have only been tested on small networks ($\leq5$ layers or width $\leq100$). In contrast, we scale our experiments to medium (width 300) and large (width 1000) networks. Due to the computational limitations of SDP solvers, LipSDP-layer and LipSDP-neuron employ the standard partitioning approximation \cite{fazlyab2019efficient}, dividing deep networks into shallow subnetworks and multiplying their Lipschitz bounds. Based on the max capacity of SDP solver, we partition medium and large networks into subnetworks of 5 and 3 layers, respectively. All SDP are solved to optimality using the solver’s default tolerance. LipDiff was accelerated using an NVIDIA RTX 4090 GPU (24GB), while all other methods were run on an Intel Xeon 6530 CPU.

\subsection{Randomly Initialized Neural Networks}
\begin{figure}[!b]
  \centering
  \subfigure[Runtime (log-scaled) vs. depth]{%
    \includegraphics[height=0.30\textwidth]{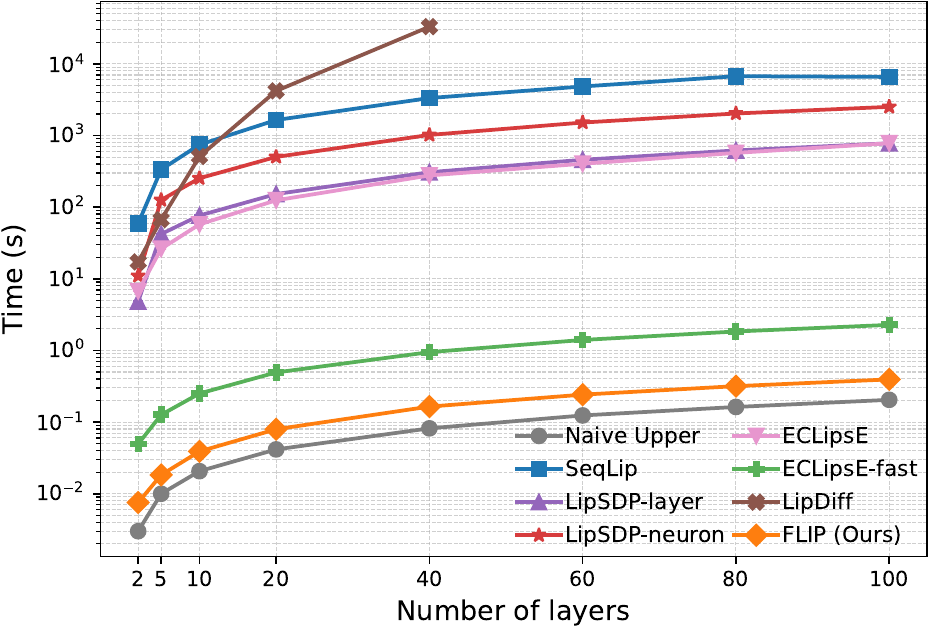}
    \label{fig:medium_time}%
  }\qquad
  \subfigure[Estimated upper bound (log-scaled) vs. depth]{%
    \includegraphics[height=0.30\textwidth]{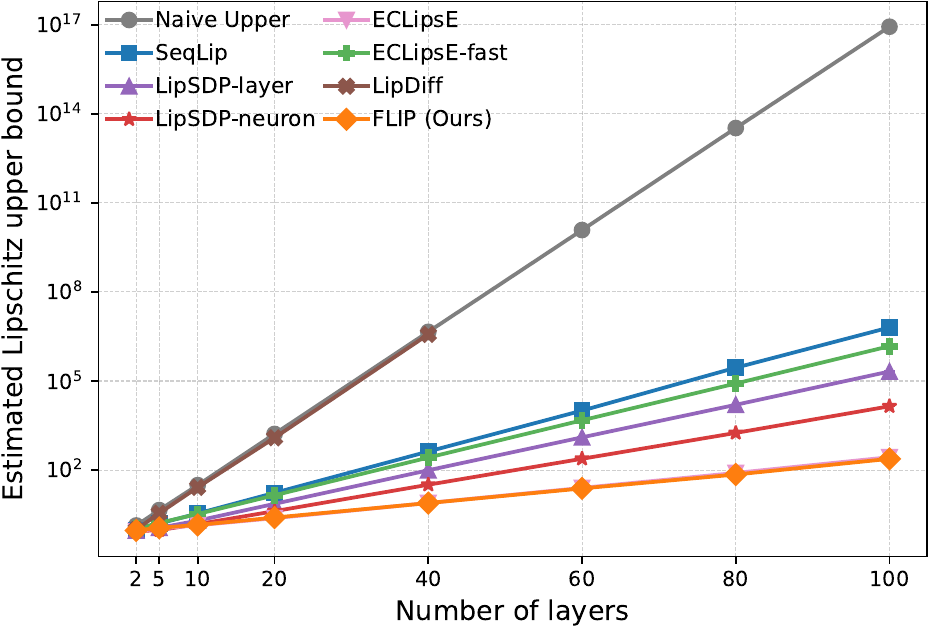}
    \label{fig:medium_bound}%
  }
  \caption{Results on medium-scale networks (width 300).}
  \label{fig:random_medium_nn}
\end{figure}

\begin{figure}[!t]
  \centering
  \subfigure[Runtime (log-scaled) vs. depth]{%
    \includegraphics[height=0.30\textwidth]{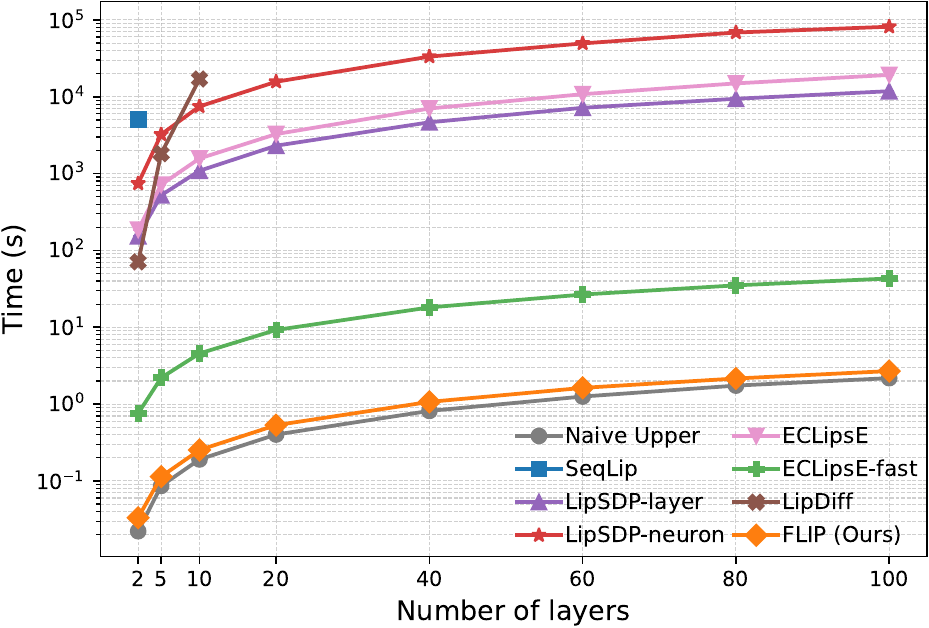}
    \label{fig:large_time}%
  }\qquad
  \subfigure[Estimated upper bound (log-scaled) vs. depth]{%
    \includegraphics[height=0.30\textwidth]{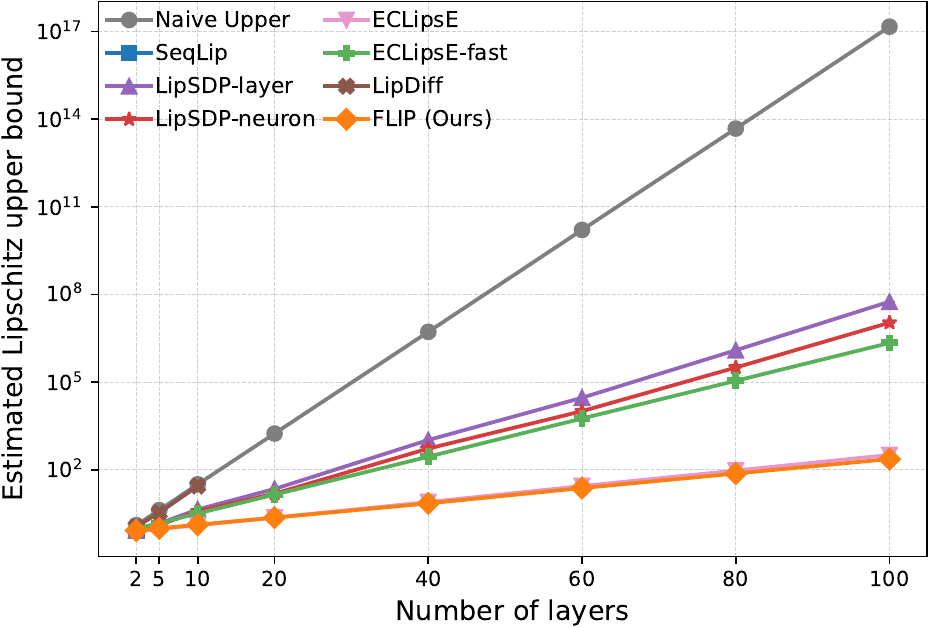}
    \label{fig:large_bound}%
  }
  \caption{Results on large-scale networks (width 1000).}
  \label{fig:random_large_nn}
\end{figure}

We first evaluated the Lipschitz upper bound estimators on randomly initialized feedforward networks. Networks were initialized using a scaled Xavier uniform initialization\cite{glorot2010understanding}, where each weight is independently sampled from a uniform distribution
$
U\Big[-\frac{3}{4}\sqrt{\frac{3}{n}}, \frac{3}{4}\sqrt{\frac{3}{n}}\Big],
$ 
with $n$ being the layer width. From random matrix theory \cite{vershynin2012introduction}, the spectral norm of a weight matrix $W \in \mathbb{R}^{n \times n}$ satisfies $\|W\|_2 \approx 1.5$, and the overall network Lipschitz constant may grow exponentially with depth. We tested medium (width 300) and large (width 1000) networks with depths from 2 to 100 and an output dimension of 20, reaching up to 100M parameters. For each network, we measured Lipschitz bounds and runtime for all methods, shown in Fig.~\ref{fig:random_medium_nn} and Fig.~\ref{fig:random_large_nn} (with logarithmic scales for clarity).

\paragraph{Computational Efficiency}
As shown in Fig.~\ref{fig:medium_time} and Fig.~\ref{fig:large_time}, FLIP's runtime is comparable to the naive upper bound and several orders of magnitude faster than other methods. This confirms our theoretical analysis that FLIP and the naive upper bound have similar time complexity while being significantly faster than alternatives. For large networks (Fig.~\ref{fig:large_time}), FLIP requires only a few seconds and is about 10$\times$ faster than ECLipsE-fast, while SeqLip, LipSDP, and ECLipsE take several hours. LipDiff encounters Out-of-Memory (OOM) errors as depth increases, and SeqLip fails to converge on large networks.

\paragraph{Tightness of Lipschitz Estimates}
Fig.~\ref{fig:medium_bound} and \ref{fig:large_bound} show that, due to the exponential relationship between depth and the Lipschitz constant in random networks, log-scale plots appear linear. FLIP and ECLipsE consistently produce the tightest upper bounds, both outperforming partitioned LipSDP, which partitions deep networks into shallow sub-networks and multiplies their Lipschitz bounds \cite{fazlyab2019efficient}, ignoring deep-layer interactions. FLIP and ECLipsE improve on partitioned LipSDP by decomposing the original SDP into nested subproblems, avoiding the loose product of isolated subnetwork bounds. Other methods, such as SeqLip, LipDiff and ECLipsE-fast, yield significantly looser bounds.

\paragraph{100M-Parameter Networks}
Table~\ref{tab:lipschitz_100_layers_width1000} reports results for large networks with width 1000 and depth 100 (corresponding to Fig.~\ref{fig:random_large_nn}). Even in this scenario, FLIP computes the tightest Lipschitz bounds in under 3 seconds. Compared to ECLipsE, FLIP achieves a 7150$\times$ speedup with tighter bounds, thanks to theoretically derived subproblem objectives and efficient secant-based solutions, rather than heuristic SDP objectives. Other methods are at least three orders of magnitude slower or produce much looser bounds.

\begin{table}[!t]
\centering
\small
\caption{Comparison of different Lipschitz estimation methods on a 100M-parameter network.}
\label{tab:lipschitz_100_layers_width1000}
\begin{tabular}{cccc}
\toprule
\textbf{Method} & \textbf{Time(s)} & \textbf{Lipschitz Bound} & \textbf{Comparison} \\
\midrule
FLIP (Ours) & \textbf{2.69} & \textbf{234.3} & \textbf{fast and accurate} \\
Naive Upper & 2.18 & $1.47{\times}10^{17}$ & fast but extremely loose \\
ECLipsE-fast \cite{xu2024eclipse} & 43.17 & $2.21{\times}10^6$ & $16.0\times$ slower, $9421\times$ looser \\
ECLipsE \cite{xu2024eclipse} & 19249 & 323.6 & $7150\times$ slower, slightly looser\\
LipSDP-layer \cite{fazlyab2019efficient} & 11814 & $5.70{\times}10^7$ & $4389\times$ slower, much looser \\
LipSDP-neuron \cite{fazlyab2019efficient} & 81554 & $1.09{\times}10^7$ & $30295\times$ slower, much looser \\
SeqLip \cite{virmaux2018lipschitz} & -- & -- & non-convergence for large-scale networks \\
LipDiff \cite{wang2024scalability} & -- & -- & CUDA OOM for large-scale networks \\
\bottomrule
\end{tabular}
\end{table}

\subsection{Neural Networks Trained on SVHN}
SVHN \cite{netzer2011reading} consists of $32 \times 32 \times 3$ images with over 600,000 training samples, making it suitable for large networks. We flattened images to 3072-dimensional vectors and trained networks with hidden width 1000, ReLU activations, depth 2--60, and output dimension 10. We held out 20\% of training data for validation and trained the remaining data with learning rate $1.0 \times 10^{-4}$, using early stopping for up to 10,000 steps. Test accuracies across network depths ranged from 69.3\% to 89.2\%.

\begin{figure}[!t]
  \centering
  \subfigure[Runtime (log-scaled) vs. depth]{%
    \includegraphics[height=0.28\textwidth]{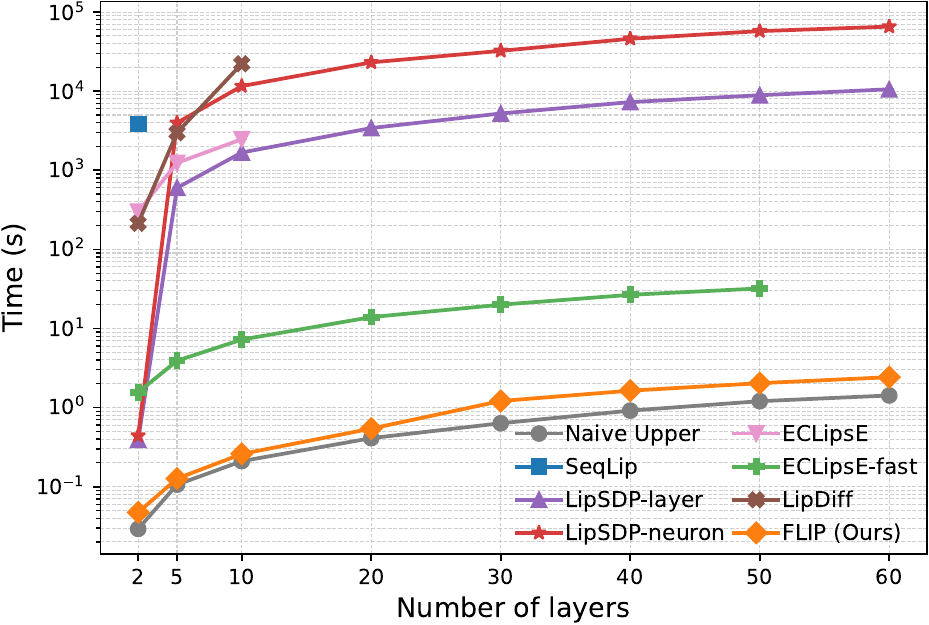}
    \label{fig:trained_time}%
  }\qquad
  \subfigure[Estimated upper bound (log-scaled) vs. depth]{%
    \includegraphics[height=0.28\textwidth]{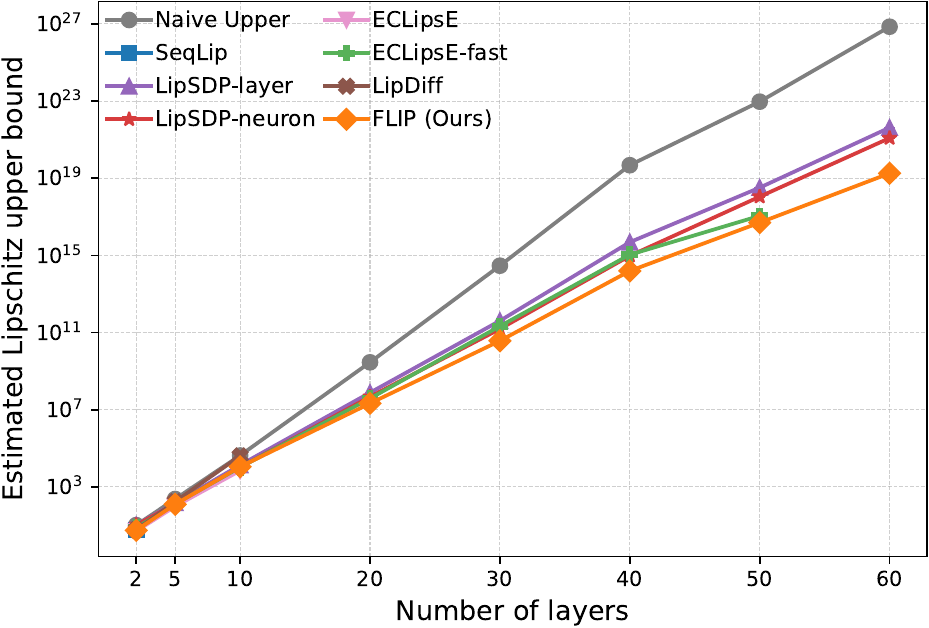}
    \label{fig:trained_bound}%
  }
  \caption{Results on trained networks (width 1000).}
  \label{fig:trained_nn}
\end{figure}

Runtime results for trained networks are shown in Fig.~\ref{fig:trained_time}. As in the random network experiments, LipDiff and SeqLip failed due to OOM and non-convergence, respectively. ECLipsE also fails as depth increases, as trained networks may violate its stronger assumptions \cite{xu2024eclipse}. FLIP remains as fast as the naive upper bound and significantly faster than all alternatives. Fig.~\ref{fig:trained_bound} shows that FLIP produces the tightest Lipschitz bounds, with differences clearly visible even on a log scale.

\subsection{Sanity Check on Small Neural Networks}

To further validate FLIP, we conduct sanity checks on small
networks using LipMIP \cite{jordan2020exactly}, which can exactly compute local Lipschitz constants under $\ell_1$ and $\ell_\infty$ norms.
We consider randomly generated, bias-free ReLU networks with
scalar outputs. Since the network is positively homogeneous, $[-1,1]^n$ contains all activation patterns, so its local Lipschitz constant over this domain equals the global one.

Let $L_1$, $L_2$, and $L_\infty$ denote the global Lipschitz
constants under the corresponding norms. For scalar-output
networks, it holds that:
$\max\left(L_1,{L_\infty}/{\sqrt{n}}\right)
\leq L_2 \leq
\min\left(\sqrt{n}L_1,L_\infty\right)
$.
We use LipMIP to compute the exact $L_1,L_\infty$,
thereby obtaining an interval for $L_2$ estimation (FLIP) as a sanity check.

We first evaluate three-layer networks with widths
$n$ from 6 to 20, and then vary the depth from 2 to 7 while
fixing the width at 10. Tables~\ref{tab:sanity_width} and~\ref{tab:sanity_depth}
report the resulting intervals and FLIP estimates.
In both experiments, FLIP consistently produces estimates
within the intervals derived from exact LipMIP results,
further providing a sanity check across network widths and depths.

\begin{table}[!t]
\centering
\small
\caption{Sanity check across network widths.}
\label{tab:sanity_width}
\begin{tabular}{ccccccccc}
\toprule
\textbf{Width} & 6 & 8 & 10 & 12 & 14 & 16 & 18 & 20 \\
\midrule
Upper Bound & 1.484 & 2.665 & 2.157 & 1.984 & 2.554 & 4.152 & 4.040 & 3.202 \\
FLIP & 1.089 & 1.654 & 1.406 & 1.041 & 1.860 & 2.045 & 2.016 & 1.640 \\
Lower Bound & 0.976 & 1.192 & 0.998 & 0.713 & 1.174 & 1.409 & 1.353 & 1.117 \\
\bottomrule
\end{tabular}
\vspace{-2pt}
\end{table}

\begin{table}[!t]
\centering
\small
\caption{Sanity check across network depths.}
\label{tab:sanity_depth}
\begin{tabular}{ccccccc}
\toprule
\textbf{Depth} & 2 & 3 & 4 & 5 & 6 & 7 \\
\midrule
Upper Bound & 2.214 & 2.492 & 3.086 & 4.874 & 6.791 & 6.156 \\
FLIP & 1.317 & 1.412 & 1.692 & 3.100 & 4.234 & 4.529 \\
Lower Bound & 0.915 & 0.997 & 1.323 & 1.910 & 2.709 & 2.564 \\
\bottomrule
\end{tabular}
\vspace{-2pt}
\end{table}

\section{Conclusions}
In this paper, we present a fast and accurate global Lipschitz estimation method for large feedforward neural networks. By applying the Schur complement, we transform LipSDP into an explicit recursive form, observing that its optimization objectives have upper and lower bounds along the recursive computation graph, corresponding to sufficiency and necessity for the SDP. Using these bounds, we construct subproblems with partial decision variables, each efficiently solvable via a secant method. Experiments on both random and trained networks demonstrate FLIP achieves the most accurate Lipschitz bounds with runtimes at several orders of magnitude faster than existing methods.

\paragraph{Future Work} 
This study focuses on classical feedforward networks with linear and activation layers. Since pooling layers and residual connections can also be represented in SDP form, we aim to extend FLIP to other large architectures such as CNNs or ResNets, facilitating the study and analysis of Lipschitz properties in practical large-scale models.

\begin{ack}
This work was conducted as independent research, with all associated expenses personally covered by the author Hongbo Chen. No external funding was received, and the authors declare no competing financial interests.
\end{ack}

\bibliographystyle{plain}
\bibliography{reference}

%%%%%%%%%%%%%%%%%%%%%%%%%%%%%%%%%%%%%%%%%%%%%%%%%%%%%%%%%%%%

\newpage
\appendix

\section{Related Work}

Estimating the Lipschitz constant of neural networks has been studied from several complementary perspectives.
A classical and widely used approach is to upper bound the Lipschitz constant by the product of the operator norms of the weight matrices \cite{szegedy2013intriguing}.
This idea also underlies a series of spectral-norm-based regularization and training methods, which aim to improve generalization, stability, or robustness by controlling layer-wise spectral norms \cite{yoshida2017spectral,miyato2018spectral,tsuzuku2018lipschitz,gouk2021regularisation}.
Such methods are simple, differentiable, and highly scalable, but they largely ignore the coupling across layers and therefore often produce conservative bounds.
To obtain tighter estimates, \cite{virmaux2018lipschitz} proposed algorithmic estimators such as AutoLip and SeqLip, while other works formulate Lipschitz estimation through sparse polynomial optimization or semidefinite programming \cite{fazlyab2019efficient,latorre2020lipschitz}.
In particular, LipSDP exploits quadratic constraints induced by slope-restricted activations and provides certified global upper bounds that are often significantly tighter than naive spectral products \cite{fazlyab2019efficient}.
However, these tighter optimization-based formulations usually come with much higher computational costs: polynomial and SDP-based methods are difficult to scale to deep or wide networks, while scalable relaxations often trade estimation accuracy for tractability.

Recent work has therefore focused on improving the scalability of optimization-based Lipschitz estimation.
For example, eigenvalue-optimization and first-order variants of SDP-based methods reduce the memory burden of standard interior-point solvers and have been applied to larger CNNs and ImageNet-scale models \cite{wang2024scalability}.
Compositional SDP approaches further decompose the large matrix verification problem into layer-wise subproblems, leading to faster estimates with different accuracy--efficiency trade-offs \cite{xu2024eclipse}.
Despite these advances, existing methods still leave a substantial gap between the speed of simple spectral products and the tightness of heavier optimization-based certificates.
This motivates the need for Lipschitz estimation methods that are simultaneously accurate, theoretically certified, and practical for large feedforward networks.

Beyond global Lipschitz estimation for standard feedforward networks, Lipschitz continuity has also been studied in several related directions.
Some works analyze or regularize specific architectures, including convolutional networks and attention-based models \cite{balan2017lipschitz,zou2019lipschitz,kim2021lipschitz,castin2023smooth}.
Others design network structures with prescribed Lipschitz guarantees, such as Parseval networks \cite{cisse2017parseval}, normalized attention layers \cite{dasoulas2021lipschitz}, Lipschitz-constrained vision transformers \cite{qi2023lipsformer,hu2024specformer}.
Another active line of work focuses on local Lipschitz constants and formal robustness verification, where bound propagation, linear relaxations, and quadratic-constraint-based certificates are used to certify robustness around individual inputs \cite{weng2018towards,zhang2018efficient,ruan2018reachability,fazlyab2020safety}.
These works are closely related in motivation, but they address different goals from our setting: they often focus on training, architectural design, or local certificates, whereas our focus is fast and accurate global Lipschitz estimation for large feedforward networks.

\section{Technical Tools}
\subsection{Schur Complement}
\label{sec:SchurC}

\begin{lemma}[Schur complement, {\cite{horn2013matrix}}]
    \label{lem:schur}
    Let
    \[
    \Phi =
    \begin{bmatrix}
    A & B^\top \\
    B & C
    \end{bmatrix}
    \]
    be a symmetric block matrix, where
    \(A\in\mathbb{R}^{n\times n}\), 
    \(B\in\mathbb{R}^{m\times n}\), and 
    \(C\in\mathbb{R}^{m\times m}\). Suppose that \(A\) and \(C\) are symmetric
    and \(C\succ 0\). Then:
    \begin{itemize}
        \item [(i)] $
        \Phi \succeq 0
        \Longleftrightarrow
        A - B^\top C^{-1}B \succeq 0.
        $

        \item [(ii)] $
        \Phi \succ 0
        \Longleftrightarrow
        A - B^\top C^{-1}B \succ 0.
        $
    \end{itemize}
\end{lemma}

\subsection{Woodbury Matrix Identity}
\label{sec:Woodbury}
\begin{lemma}[Woodbury matrix identity, {\cite{horn2013matrix}}]
    \label{lem:woodbury}
    Let \(A\in\mathbb{R}^{n\times n}\), \(C\in\mathbb{R}^{k\times k}\), 
    \(U\in\mathbb{R}^{n\times k}\), and \(V\in\mathbb{R}^{k\times n}\).
    Suppose that \(A\) and \(C\) are invertible, and that
    \(C^{-1}+VA^{-1}U\) is invertible. Then
    \[
    \left(A+UCV\right)^{-1}
    =
    A^{-1}
    -
    A^{-1}U
    \left(C^{-1}+VA^{-1}U\right)^{-1}
    VA^{-1}.
    \]
\end{lemma}

\section{Full proofs}
\subsection{Proof of Lemma \ref{lem:sdp-sdp2}}

It can be observed that Problems \eqref{eq:SDP} and \eqref{eq:SDP2} are equivalent if $M'\succeq0$ is equivalent to $M\succeq 0$. 
We now proceed to prove that \( M' \succeq 0 \) if and only if \( M \succeq 0 \).

Applying Lemma \ref{lem:schur}(i) to \( M' \) with respect to the lower-right block \( I \succ 0 \), we know that \( M' \succeq 0 \) if and only if
\[
L^2 H\bigl(\{T_i'\}\bigr)
- \tilde{W}_l^\top I^{-1} \tilde{W}_l \succeq 0.
\] 

With \( T_i' = \frac{T_i}{L^2} \) and the definition of \( H(\{T_i'\}) \) in mind, it can be easily verified that 
\[
L^2 H\bigl(\{T_i'\}\bigr)
- \tilde{W}_l^\top I^{-1} \tilde{W}_l = M,
\]
which completes the proof.

\subsection{Proof of Lemma \ref{lem:Handsdp}}

\subsubsection{Proof of statement (i)}
The proof can be seen in Section \ref{sec.expl}.

\subsubsection{Proof of statement (ii)}
For a vector \( \xb = (\xb_1, \xb_2) \), we have
\[
\begin{aligned}
& \xb^{\top} M' \xb \\
=&\ (\xb_1, \xb_2)^{\top} \begin{pmatrix} 
L^2 H\left( \left\{ T_i' \right\} \right) & \tilde{W}_{l}^{\top} \\
\tilde{W}_{l} & I
\end{pmatrix} (\xb_1, \xb_2) \\
=&\ L^2 \xb_{1}^{\top} H\left( \left\{ T_{i}' \right\} \right) \xb_1 + \| \xb_2 \|_2^2 + 2 \xb_1^{\top} \tilde{W}_{l}^{\top} \xb_2 .
\end{aligned}
\]

Since \( H\left( \left\{ T_i' \right\} \right) \) is singular positive semidefinite, choose \( \xb_1 \) such that \( \xb_{1}^{\top} H\left( \left\{ T_i' \right\} \right) \xb_1 = 0 \), and set \( \xb_2 = -\tilde{W}_{l} \xb_1 \). Then the above expression evaluates to \( -\| \tilde{W}_{l} \xb_1 \|_2^2 \).

When $\mathcal{N}(H) \nsubseteq \mathcal{N}(\tilde{W}_l)$, there exists some vector \( \xb_1 \) satisfying \( \xb_{1}^{\top} H\left( \left\{ T_i' \right\} \right) \xb_1 = 0 \) while \( \tilde{W}_{l} \xb_1 \) is not the zero vector. Consequently, there exists a vector \( \xb \) such that \( \xb^{\top} M' \xb < 0 \), violating the constraint. Hence, Problem \eqref{eq:SDP2} does not have a solution.

\subsubsection{Proof of statement (iii)} 
Given that $M'\succeq0$ has a necessary condition that its upper-left block, $L^2H\left( \left\{ T_i' \right\} \right)$, is semipositive, with $L^2>0$, we directly complete the proof.

\subsection{Proof of Lemma \ref{lem:HandB}}

\textit{Proof of  Necessity:} Since \( H\left( \left\{ T_{i}' \right\} \right) \succ 0 \), each diagonal block satisfies \( T_{i}' \succ 0 \). Apply the Schur complement in Lemma \ref{lem:schur}(ii) sequentially along the diagonal blocks of \( H\left( \left\{ T_{i}' \right\} \right) \). By properties of the Schur complement, each upper-left block in the process satisfies
\[
2T_{i}' - T_{i}' W_{i-1} C_{i-1} W_{i-1}^{\top} T_{i}' = T_{i}' \left( 2{T_{i}'}^{-1} - W_{i-1} C_{i-1} W_{i-1}^{\top} \right) T_{i}' \succ 0.
\]
Since congruence transformations preserve definiteness, we obtain
\[
2{T_{i}'}^{-1} - W_{i-1} C_{i-1} W_{i-1}^{\top}=2{T_{i}'}^{-1} - B_{i-1}  \succ 0.
\]

\textit{Proof of Sufficiency:} 
First, we prove by induction that each \( T_{i}' \succ 0 \) and \( C_i \succ 0 \). 
    
    We have \( C_0 = I_{n_0} \succ 0 \) and \( B_0 = W_0 C_0 W_{0}^{\top} \succeq 0 \). 
    
    Assume \( B_{i-1} \succeq 0 \). Since \( 2{T_{i}'}^{-1} - B_{i-1} \succ 0 \), it follows that \( {T_{i}'}^{-1} \succ 0 \). Then
    \[
    C_i = \frac{1}{4} \left( 2{T_{i}'}^{-1} + B_{i-1} \left( 2{T_{i}'}^{-1} - B_{i-1} \right)^{-1} B_{i-1} + B_{i-1} \right) \succ 0,
    \]
    and consequently \( B_i = W_i C_i W_{i}^{\top} \succeq 0 \).
    
    From \( C_i \succ 0 \), we obtain
    \[
    C_{i}^{-1} = 2T_{i}' - T_{i}' W_{i-1} C_{i-1} W_{i-1}^{\top} T_{i}' \succ 0.
    \]
    Starting from \( C_{l}^{-1} \succ 0 \) and expanding to the upper-left corner using Schur complements, we finally obtain \( H\left( \left\{ T_i' \right\} \right) \). By properties of the Schur complement, it follows that \( H\left( \left\{ T_i' \right\} \right) \succ 0 \).

\subsection{Proof of Theorem \ref{thm:rec}}
By Lemma~\ref{lem:sdp-sdp2}, after the reparameterization
$
T_i'=\frac{T_i}{L^2}
$ for $i=1,\ldots,l$, the original Problem \eqref{eq:SDP} is equivalent to Problem~\eqref{eq:SDP2}. For fixed
\(\{T_i'\}_{i=1}^l\), Lemma~\ref{lem:Handsdp} shows that, in the nontrivial feasible case,
we restrict to \(H(\{T_i'\})\succ 0\). Moreover, the optimal value admits
the recursive representation
$
L^2=\|W_l C_l W_l^\top\|_2,
$
where
\[
\ba
&C_0=I,\qquad 
B_{i-1}=W_{i-1}C_{i-1}W_{i-1}^\top,\\
&C_i
=
\frac14\left(
2T_i^{\prime -1}
+
B_{i-1}
+
B_{i-1}
\left(2T_i^{\prime -1}-B_{i-1}\right)^{-1}
B_{i-1}
\right).
\ea
\]

By Lemma~\ref{lem:HandB}, the condition \(H(\{T_i'\})\succ 0\) is equivalent to
$
2T_i^{\prime -1}-B_{i-1}\succ 0
$ for $i=1,\ldots,l$.
Now define
$
A_i:=2T_i^{\prime -1}
$ for $i=1,\ldots,l$.
Since each \(T_i'\) is positive diagonal, each \(A_i\) is also positive
diagonal. Substituting this reparameterization into the recursion above gives
\[
\ba
&C_0=I,\qquad 
B_{i-1}=W_{i-1}C_{i-1}W_{i-1}^\top,\\
&C_i
=
\frac14 A_i
+
\frac14 B_{i-1}
+
\frac14 B_{i-1}(A_i-B_{i-1})^{-1}B_{i-1},
\ea
\]
with the constraint
\[
A_i-B_{i-1}\succ 0.
\]
Therefore Problem~\((2)\) is equivalently written as the explicit recursive form in Problem
\eqref{eq:recur}. Hence the proof is complete.

\subsection{Proof of Lemma \ref{lem:aux1}}
\label{app:lemmaaux2}

{\em Proof of (i)}: Since $B$ is a nonzero positive semidefinite matrix, it admits the orthogonal decomposition
$
B=V\Lambda V^\top,
$
where $V$ is an orthogonal matrix satisfying
\begin{equation}
\label{eq:vv}
VV^\top=V^\top V=I,
\end{equation}
and $\Lambda$ is a diagonal matrix containing the eigenvalues of $B$.

Let
$
A=2\|B\|_2 I,
$
which clearly satisfies $A\succ B$. Then, by $F(A,B)=A+B(A-B)^{-1}B$ and \eqref{eq:vv}, we have
\[
\begin{aligned}
\|F(A,B)\|_2
=&\|F(2\|B\|_2 I,B)\|_2 \\
=&\left\|2\|B\|_2 I+B(2\|B\|_2 I-B)^{-1}B\right\|_2 \\
=&\left\|2\|B\|_2 VV^\top
+V\Lambda V^\top
\left(2V\|B\|_2 V^\top-V\Lambda V^\top\right)^{-1}
V\Lambda V^\top\right\|_2 \\
=&\left\|2\|B\|_2 VV^\top
+V\Lambda
\left(2\|B\|_2 I-\Lambda\right)^{-1}
\Lambda V^\top\right\|_2 \\
=&\left\|2\|B\|_2 I+\Lambda^2
\left(2\|B\|_2 I-\Lambda\right)^{-1}\right\|_2,
\end{aligned}
\]
where the fourth equality follows from
\begin{equation}
    \label{eq:inver}
\left(2V\|B\|_2 V^\top-V\Lambda V^\top\right)^{-1}
=
V\left(2\|B\|_2 I-\Lambda\right)^{-1}V^\top,
\end{equation}
since $2\|B\|_2 I-\Lambda$ is diagonal, and the last equality uses the fact that orthogonal transformations preserve the spectral norm.

Observe that
$
2\|B\|_2 I+\Lambda^2(2\|B\|_2 I-\Lambda)^{-1}
$
is diagonal, and each diagonal entry satisfies
\[
\left[
2\|B\|_2 I+\Lambda^2(2\|B\|_2 I-\Lambda)^{-1}
\right]_{ii}
\le 3\|B\|_2,
\]
with equality attained when the index $i$ corresponds to the largest eigenvalue of $\Lambda$. Therefore,
\[
\begin{aligned}
\|F(A,B)\|_2
=
\left\|
2\|B\|_2 I+\Lambda^2(2\|B\|_2 I-\Lambda)^{-1}
\right\|_2
=
3\|B\|_2.
\end{aligned}
\]

Since this bound is attained by choosing $A=2\|B\|_2 I$, we obtain
\[
\min_{A-B\succ0}\|F(A,B)\|_2
\le
\|F(2\|B\|_2 I,B)\|_2
=
3\|B\|_2,
\]
which completes the proof of (i).

{\em Proof of (ii)}:
For any diagonal matrix $A$ and any nonzero positive semidefinite matrix $B$ satisfying $A\succ B$, we have
\[
\begin{aligned}
&WF(A,B)W^\top-3WBW^\top \\
=&WAW^\top
+WB(A-B)^{-1}BW^\top
-3WBW^\top \\
=&W(A-B)W^\top
+WB(A-B)^{-1}BW^\top
-2WBW^\top \\
=&W(A-B)W^\top
+WB(A-B)^{-1}BW^\top \\
&\quad
-2W(A-B)^{1/2}(A-B)^{-1/2}BW^\top \\
=&\Big(
W(A-B)^{1/2}
-
WB(A-B)^{-1/2}
\Big)
\Big(
W(A-B)^{1/2}
-
WB(A-B)^{-1/2}
\Big)^\top
\succeq 0,
\end{aligned}
\]
where the first equality follows from the definition of $F(A,B)$.

Hence,
\[
WF(A,B)W^\top+WBW^\top
\succeq
4WBW^\top.
\]
Since both sides are positive semidefinite, taking the spectral norm yields
\[
\left\|
WF(A,B)W^\top+WBW^\top
\right\|_2
\ge
4\|WBW^\top\|_2.
\]

Given that the above inequality holds for any admissible $A$, minimizing the left-hand side over all $A$ such that $A-B\succ0$ preserves the inequality, which completes the proof of (ii).

\subsection{Proof of Theorem \ref{thm:upbound}}
We have
\[
\ba
&\min_{\{A_i\}}
\|W_l C_l W_l^\top\|_2 \\
\leq\ &
\min_{\{A_i\}-A_l}
\min_{A_l}
\frac{1}{4}
\|W_l F(A_l,B_{l-1})W_l^\top\|_2
+
\frac{1}{4}
\|\Omega_{l-1}C_{l-1}\Omega_{l-1}^\top\|_2 \\
\leq\ &
\min_{\{A_i\}-A_l}
\frac{3}{4}
\|W_l\|_2^2
\|B_{l-1}\|_2
+
\frac{1}{4}
\|\Omega_{l-1}C_{l-1}\Omega_{l-1}^\top\|_2 \\
\leq\ &
\min_{\{A_i\}-A_l}
\frac{3}{4}
s_{l-1}
\|C_{l-1}\|_2
+
\frac{1}{4}
\|\Omega_{l-1}C_{l-1}\Omega_{l-1}^\top\|_2 \\
\leq\ &
\min_{\{A_i\}-A_l}
\frac{3}{16}
s_{l-1}
\|F(A_{l-1},B_{l-2})\|_2
+
\frac{3}{16}
s_{l-1}
\|B_{l-2}\|_2 \\
&\quad
+
\frac{1}{16}
\|\Omega_{l-1}
F(A_{l-1},B_{l-2})
\Omega_{l-1}^\top\|_2
+
\frac{1}{16}
\|\Omega_{l-2}
C_{l-2}
\Omega_{l-2}^\top\|_2 \\
\leq\ &
\min_{\{A_i\}-A_l-A_{l-1}}
\frac{9}{16}
s_{l-1}
\|B_{l-2}\|_2
+
\frac{3}{16}
s_{l-1}
\|B_{l-2}\|_2 \\
&\quad
+
\frac{3}{16}
s_{l-1}
\|B_{l-2}\|_2
+
\frac{1}{16}
\|\Omega_{l-2}
C_{l-2}
\Omega_{l-2}^\top\|_2 \\
\leq\ &
\min_{\{A_i\}-A_l-A_{l-1}}
\frac{15}{16}
s_{l-2}
\|C_{l-2}\|_2
+
\frac{1}{16}
\|\Omega_{l-2}
C_{l-2}
\Omega_{l-2}^\top\|_2 \\
\leq\ &
\min_{\{A_i,\;i\le l-z\}}
\left(
1-\left(\frac{1}{4}\right)^z
\right)
s_{l-z}
\|C_{l-z}\|_2
+
\left(\frac{1}{4}\right)^z
\|\Omega_{l-z}
C_{l-z}
\Omega_{l-z}^\top\|_2 \\
=\ &
\min_{\{A_i,\;i\le l-z\}}
\Phi_{l-z}^{\mathrm{up}}
\left(C_{l-z}\right).
\ea
\]
Here, the first inequality follows from the recursive structure in \eqref{eq:recur} together with  $\Omega_{i} = \prod_{k=i}^{l} W_{k}$ and $s_{i} := \prod_{k=i}^{l}\| W_{k}\|_2^{2}$, the second inequality follows from Lemma \ref{lem:aux1}, and the remaining inequalities are obtained by repeatedly applying the same argument recursively from $\{A_i\}$ to $\{A_i\mid i\le l-z\}$.  Then we complete the proof.

\subsection{Proof of Theorem~\ref{thm:sub_bound}}
\label{app:proof_sub_bound}
For any feasible intermediate state $C_i$, define the optimal
continuation value as
\begin{equation}
V_i(C_i)
:=
\inf_{A_{i+1},\ldots,A_l}
\|W_l C_l W_l^\top\|_2,
\end{equation}
where the remaining variables are jointly optimized over
the feasible set.

By definition,
$V_0(C_0)=L_{\mathrm{LipSDP}}^2$ and
$V_l(\widehat C_l)=L_{\mathrm{FLIP}}^2$.

For each $i=1,\ldots,l$, the continuation values satisfy
\begin{equation}
V_{i-1}(\widehat C_{i-1})
=
\inf_{A_i}
V_i\bigl(C_i(A_i,\widehat C_{i-1})\bigr).
\end{equation}
Define the suboptimality introduced by the $i$-th FLIP
decision as
\begin{equation}
\delta_i
:=
V_i(\widehat C_i)
-
V_{i-1}(\widehat C_{i-1})
\geq 0.
\end{equation}
Summing over all layers yields the telescoping identity
\begin{equation}
L_{\mathrm{FLIP}}^2-L_{\mathrm{LipSDP}}^2
=
\sum_{i=1}^l \delta_i.
\label{eq:sub_telescoping}
\end{equation}

By the bound backpropagation results in
Theorems~\ref{thm:lowbound} and
\ref{thm:upbound}, the continuation value satisfies
\begin{equation}
\Phi_i^{\mathrm{low}}(C_i)
\leq V_i(C_i)
\leq \Phi_i^{\mathrm{up}}(C_i)
\label{eq:sub_sandwich}
\end{equation}
for every feasible $C_i$.

Recall that $C_i^{\mathrm{low}}$ minimizes
$\Phi_i^{\mathrm{low}}$ over the feasible $i$-th
subproblem with the preceding result $\widehat C_{i-1}$.
Consequently,
\begin{equation}
\begin{aligned}
V_{i-1}(\widehat C_{i-1})
&=\inf_{A_i}
V_i\bigl(C_i(A_i,\widehat C_{i-1})\bigr)\\
&\geq \inf_{A_i}
\Phi_i^{\mathrm{low}}
\bigl(C_i(A_i,\widehat C_{i-1})\bigr)\\
&=\Phi_i^{\mathrm{low}}(C_i^{\mathrm{low}}).
\end{aligned}
\end{equation}

Recall the original relaxed objective, $\eta_i\geq0$,
\begin{equation}
\Phi_i^{\mathrm{comb}}(C_i)
:=
(1-\eta_i)\Phi_i^{\mathrm{low}}(C_i)
+\eta_i s_i\|C_i\|_2,
\end{equation}

The $i$-th FLIP subproblem minimizes the balanced relaxed objective 
\begin{equation}
\Phi_i(C_i)
:=
(1-\eta_i)\Phi_i^{\mathrm{low}}(C_i)
+\eta_i\widetilde{s}_i\|C_i\|_2,
\end{equation}
Since $\widehat C_i$ minimizes $\Phi_i$ and
$C_i^{\mathrm{low}}$ minimizes $\Phi_i^{\mathrm{low}}$
over the same feasible set, we have
\begin{equation}
\begin{aligned}
\Phi_i(\widehat C_i)&\leq\Phi_i(C_i^{\mathrm{low}}),\\
\Phi_i^{\mathrm{low}}(C_i^{\mathrm{low}})
&\leq\Phi_i^{\mathrm{low}}(\widehat C_i).
\end{aligned}
\end{equation}
Subtracting the two inequalities yields:
\begin{equation}
\eta_i\widetilde{s}_i\|\widehat C_i\|_2\leq\eta_i\widetilde{s}_i\|C_i^{\mathrm{low}}\|_2
\end{equation}
For $\eta_i>0$, the condition $\Omega_i\neq0$ implies
$\widetilde{s}_i=\|\Omega_i\|_2^2>0$, and hence
$\|\widehat C_i\|_2\leq\|C_i^{\mathrm{low}}\|_2$.
Since $s_i\geq\widetilde{s}_i$, it follows that
\begin{equation}
\label{eq:comb_hat}
\begin{aligned}
&\Phi_i^{\mathrm{comb}}(\widehat C_i)
-\Phi_i^{\mathrm{comb}}(C_i^{\mathrm{low}})\\
=&\Phi_i(\widehat C_i)-\Phi_i(C_i^{\mathrm{low}})\\
&+\eta_i(s_i-\widetilde{s}_i)
\left(\|\widehat C_i\|_2-\|C_i^{\mathrm{low}}\|_2\right)
\leq0.
\end{aligned}
\end{equation}
For $\eta_i=0$, the inequality \eqref{eq:comb_hat} holds directly since
$\Phi_i^{\mathrm{comb}}=\Phi_i=\Phi_i^{\mathrm{low}}$.

Combining these inequalities gives
\begin{equation}
\begin{aligned}
\delta_i
&=V_i(\widehat C_i)
-V_{i-1}(\widehat C_{i-1})\\
&\leq
\Phi_i^{\mathrm{up}}(\widehat C_i)
-\Phi_i^{\mathrm{low}}(C_i^{\mathrm{low}})\\
&=
\Phi_i^{\mathrm{comb}}(\widehat C_i)
+(1-\gamma)\Delta_i(\widehat C_i)
-\Phi_i^{\mathrm{low}}(C_i^{\mathrm{low}})\\
&\leq
\Phi_i^{\mathrm{comb}}(C_i^{\mathrm{low}})
+(1-\gamma)\Delta_i(\widehat C_i)
-\Phi_i^{\mathrm{low}}(C_i^{\mathrm{low}})\\
&=
(1-\gamma)\Delta_i(\widehat C_i)
+\gamma\Delta_i(C_i^{\mathrm{low}}).
\end{aligned}
\end{equation}

Summing this inequality over $i=1,\ldots,l$
and applying \eqref{eq:sub_telescoping}
completes the proof.

\subsection{Proof of Theorem \ref{thm:con}}

\subsubsection{Nonemptiness of the Feasible Set}

We first verify that the feasible set is nonempty. For \eqref{eq:simple}, the feasible set is given by
$
\{a\mid aI\succ B\}.
$
Since $B$ is positive semidefinite, the constraint $aI\succ B$ requires
$
a>\lambda_{\max},
$
where $\lambda_{\max}$ denotes the largest eigenvalue of $B$. Hence, the feasible set can be written as
$
\{a\mid a>\lambda_{\max}\}.
$
Since $\lambda_{\max}$ is finite, the feasible set is nonempty.

\subsubsection{Attainability of the Optimal Solution}

Recall that $B\succeq0$ and $\lambda_{\max}>0$. Since
$\mathbf{u}_{\max}$ is a unit eigenvector of $B$ associated
with $\lambda_{\max}$, we have
\begin{equation}
C(a)
\!=\!\frac{1}{4}\left(aI\!+\!B\!+\!B(aI\!-\!B)^{-1}B\right)=
\frac{1}{4}
V
\left(
a^2(aI\!-\!\Lambda)^{-1}
\right)
V^\top
\!\succeq\!
\frac{a^2}{4(a-\lambda_{\max})}
\mathbf{u}_{\max}\mathbf{u}_{\max}^{\top}.
\end{equation}
Consequently,
\begin{equation}
\label{eq:J_lowbound}
\begin{aligned}
J(a)
&\geq (1-\eta)\|\Omega C(a)\Omega^\top\|_2\\
&\geq \frac{(1-\eta)a^2}{4(a-\lambda_{\max})}
\|\Omega\mathbf{u}_{\max}\|_2^2.
\end{aligned}
\end{equation}
Since $\eta<1$, $\lambda_{\max}>0$, and
$\Omega\mathbf{u}_{\max}\neq0$, by \eqref{eq:J_lowbound}, we have:
\begin{equation}
\lim_{a\to\lambda_{\max}^{+}}J(a)=+\infty.
\end{equation}
Moreover, 
\begin{equation}
J(a)
\rightarrow+\infty
\quad\text{as }a\rightarrow+\infty.
\end{equation}
Since $J(a)$ is continuous on the feasible
interval $(\lambda_{\max},+\infty)$ and diverges
at both endpoints (coercive), its minimum is attained at some
$a^*>\lambda_{\max}$.

\subsubsection{Convexity of $J(a)$ over the Feasible Set}

Next, we prove the convexity of $J(a)$ defined in \eqref{eq:simple} over the feasible set
$
a>\lambda_{\max},
$
whose form is given by
\[
J(a)
=
(1-\eta)\|\Omega C(a)\Omega^\top\|_2
+
\eta s\|C(a)\|_2.
\]

We first consider the term $\|\Omega C(a)\Omega^\top\|_2$. By definition,
\begin{equation}
\label{eq:Omfva}
\|\Omega C(a)\Omega^\top\|_2
=
\max_{\|\vb\|_2=1}
\vb^\top
\Omega C(a)\Omega^\top
\vb
=
\max_{\|\vb\|_2=1}
f_{\vb}(a),
\end{equation}
where we define
$
f_{\vb}(a)
:=
\vb^\top
\Omega C(a)\Omega^\top
\vb.
$
The following lemma establishes the convexity of the quadratic form.

\begin{lemma}
\label{lem:fv}
For $C(a)$ defined in \eqref{eq:simple}, and for any fixed vector $\ub$, the function
\[
f_{\ub}(a)
=
\ub^\top C(a)\ub
\]
is convex for $
a>\lambda_{\max}.
$
\end{lemma}

\begin{proof}

We first examine the expression of $C(a)$ in \eqref{eq:simple}. Since $B$ is positive semidefinite, it admits the orthogonal decomposition
$
B=V\Lambda V^\top,
$
where $V$ is an orthogonal matrix satisfying \eqref{eq:vv}, and $\Lambda$ is a diagonal matrix containing the eigenvalues of $B$.

Using \eqref{eq:vv}, we obtain
\begin{equation}
\label{eq:CEXP}
\begin{aligned}
C(a)
&=
\frac{1}{4}aI
+
\frac{1}{4}B(aI-B)^{-1}B
+
\frac{1}{4}B \\
&=
\frac{1}{4}aVV^\top
+
\frac{1}{4}
V\Lambda V^\top
\left(
aVV^\top
-
V\Lambda V^\top
\right)^{-1}
V\Lambda V^\top
+
\frac{1}{4}
V\Lambda V^\top \\
&=
\frac{1}{4}aVV^\top
+
\frac{1}{4}
V\Lambda
(aI-\Lambda)^{-1}
\Lambda
V^\top
+
\frac{1}{4}
V\Lambda V^\top \\
&=
\frac{1}{4}
V
\left(
aI
+
\Lambda^2(aI-\Lambda)^{-1}
+
\Lambda
\right)
V^\top.
\end{aligned}
\end{equation}
Here, the first equality follows from \eqref{eq:simple}, the second uses the decomposition $B=V\Lambda V^\top$, and the third follows from \eqref{eq:inver}.

Let
$
\qb:=V^\top\ub.
$
Then,
\begin{equation}
    \label{eq:fua}
\begin{aligned}
f_{\ub}(a)
&=
\ub^\top C(a)\ub \\
&=
\frac{1}{4}
\qb^\top
\left(
aI
+
\Lambda^2(aI-\Lambda)^{-1}
+
\Lambda
\right)
\qb \\
&=
\frac{1}{4}
\sum_j
[\qb]_j^2
\left(
a
+
\frac{\lambda_j^2}{a-\lambda_j}
+
\lambda_j
\right),
\end{aligned}
\end{equation}
where $\{\lambda_j\}$ are the eigenvalues of $\Lambda$.

Consider each scalar term
\begin{equation}
\label{eq:lambdaja}
a
+
\frac{\lambda_j^2}{a-\lambda_j}
+
\lambda_j.
\end{equation}
For
$
a>\lambda_{\max}\ge\lambda_j,
$
its second derivative is
\[
\frac{2\lambda_j^2}{(a-\lambda_j)^3}>0,
\]
which implies that \eqref{eq:lambdaja} is convex in $a$. Since $[\qb]_j^2\ge0$, the function $f_{\ub}(a)$ is a nonnegative weighted sum of convex functions, and is therefore convex for
$
a>\lambda_{\max}.
$
\end{proof}

Applying Lemma \ref{lem:fv} with
$
\ub:=\Omega^\top\vb,
$
we conclude that $f_{\vb}(a)$ in \eqref{eq:Omfva} is convex for
$
a>\lambda_{\max}.
$

Next we are ready to analyze the convexity of $\|\Omega C(a_1)\Omega^\top\|_2$.
Consider any two points
$
a_1,a_2>\lambda_{\max}
$
in the feasible region and any
$
0\le t\le1.
$
Let $\vb$ be a unit eigenvector
$
\|\vb\|_2=1
$
corresponding to the largest eigenvalue of the matrix
$
\Omega C\bigl(ta_1+(1-t)a_2\bigr)\Omega^\top.
$
Then,
\[
\begin{aligned}&\left\|
\Omega
C\bigl(ta_1+(1-t)a_2\bigr)
\Omega^\top
\right\|_2 \\
=\ &\vb^\top
\Omega
C\bigl(ta_1+(1-t)a_2\bigr)
\Omega^\top
\vb \\
=\ &
f_{\Omega^\top\vb}
\bigl(ta_1+(1-t)a_2\bigr) \\
\le\ &
t
f_{\Omega^\top\vb}(a_1)
+
(1-t)
f_{\Omega^\top\vb}(a_2) \\
=\ &
t\,
\vb^\top
\Omega C(a_1)\Omega^\top
\vb
+
(1-t)\,
\vb^\top
\Omega C(a_2)\Omega^\top
\vb \\
\le\ &
t
\max_{\|\vb\|_2=1}
\vb^\top
\Omega C(a_1)\Omega^\top
\vb 
+
(1-t)
\max_{\|\vb\|_2=1}
\vb^\top
\Omega C(a_2)\Omega^\top
\vb \\
=\ &
t
\|\Omega C(a_1)\Omega^\top\|_2
+
(1-t)
\|\Omega C(a_2)\Omega^\top\|_2,
\end{aligned}
\]
where the first inequality follows from the convexity of
$f_{\Omega^\top\vb}$
established in Lemma \ref{lem:fv}. Therefore,
$
\|\Omega C(a)\Omega^\top\|_2
$
is convex over the feasible region
$
a>\lambda_{\max}.
$
% This can also be interpreted as an application of Danskin's theorem over the feasible interval.

For the second term $\|C(a)\|_2$, it can be regarded as a special case of
$
\|\Omega C(a)\Omega^\top\|_2
$
with
$
\Omega=I.
$
Since the convexity of $\|\Omega C(a)\Omega^\top\|_2$ has already been established, it follows immediately that $\|C(a)\|_2$ is also convex for
$
a>\lambda_{\max}.
$

Finally, since
$
1-\eta\ge0$ and 
$\eta s\ge0,
$
the objective function $J(a)$ is a nonnegative weighted sum of two convex functions over the feasible set. Hence, $J(a)$ is convex, and the problem is therefore a convex optimization problem.

\subsection{Proof of Proposition \ref{pro:pJ}}

We analyze the two terms in the objective function $J(a)$ separately.
For the term $\eta s\|C(a)\|_2$, we have
\[
\begin{aligned}
\|C(a)\|_2
&= \frac{1}{4}
\left\|
V
\left(
aI
+
\Lambda^2(aI-\Lambda)^{-1}
+
\Lambda
\right)
V^\top
\right\|_2 \\
&= \frac{1}{4}
\left\|
aI
+
\Lambda^2(aI-\Lambda)^{-1}
+
\Lambda
\right\|_2 \\
&= \frac{1}{4}\max_{j} \left( a + \frac{\lambda_{j}^2}{a - \lambda_{j}} + \lambda_{j} \right) \\
&= \frac{1}{4}\left( a + \frac{\lambda_{\max}^2}{a - \lambda_{\max}} + \lambda_{\max} \right),
\end{aligned}
\]
where the first equality follows from \eqref{eq:CEXP}, the second uses \eqref{eq:vv} and the invariance of the spectral norm under orthogonal transformations, the third holds because $\Lambda$ is diagonal with eigenvalues $\{\lambda_j\}$, and the last equality follows from the monotonicity of the function $a + \frac{\lambda^2}{a - \lambda} + \lambda$ with respect to $\lambda$.

Taking derivatives, we obtain
\begin{equation}
\label{der_first}
\frac{{\partial}}{{\partial}a} \big( \eta s \|C(a)\|_2 \big)
= \frac{\eta s}{4} \left( 1 - \frac{\lambda_{\max}^2}{(a - \lambda_{\max})^2} \right).
\end{equation}

For the second term, note that
\[
\|\Omega C(a)\Omega^\top\|_2
=
\max_{\|\vb\|_2=1}
g(a,\vb),
\]
where
$
g(a,\vb)
:=
\vb^\top \Omega C(a)\Omega^\top \vb.
$
We first compute the derivative of $g(a,\vb)$. Let $\qb := V^\top \Omega^\top \vb$. Then
\[
\begin{aligned}
\frac{{\partial} g(a,\vb)}{{\partial} a}
&= \frac{{\partial}}{{\partial} a} \vb^\top \Omega C(a) \Omega^\top \vb \\
&= \frac{1}{4} \frac{{\partial}}{{\partial} a} \sum_j q_j^2 
\left( a + \frac{\lambda_j^2}{a - \lambda_j} + \lambda_j \right) \\
&= \frac{1}{4} \sum_j q_j^2 
\left( 1 - \frac{\lambda_j^2}{(a - \lambda_j)^2} \right),
\end{aligned}
\]
where the second equality follows from \eqref{eq:fua}.

For a fixed $a$, let $\mathcal{E}_{\max}\big(\Omega C(a) \Omega^\top\big)$ denote the eigenspace corresponding to the largest eigenvalue of $\Omega C(a) \Omega^\top$. Then any unit vector $\vb \in \mathcal{E}_{\max}\big(\Omega C(a) \Omega^\top\big)$ attains the maximum, i.e.,
\[
\|\Omega C(a)\Omega^\top\|_2
=
g(a,\vb),
\quad
\vb \in \mathcal{E}_{\max}\big(\Omega C(a) \Omega^\top\big),\ \|\vb\|_2=1.
\]

Since $g(a,\vb)$ is differentiable in $a$ for every $\vb$, and its derivative is continuous in $\vb$, we can apply Danskin's theorem. This yields
\begin{equation}
\label{eq:deri_second}
\begin{aligned}
\partial \big\|(1-\eta)\Omega C(a) \Omega^\top\big\|_2
&= (1-\eta)\,\partial \left( \max_{\|\vb\|_2 = 1} g(a,\vb) \right) \\
&= (1-\eta)\operatorname{conv} \left\{ \frac{{\partial} g(a,\vb)}{{\partial} a} \;\Big|\; 
\vb \in \mathcal{E}_{\max}\big(\Omega C(a) \Omega^\top\big),\ \|\vb\|_2 = 1 \right\} \\
&= \frac{1-\eta}{4} \operatorname{conv} \left\{ 
\sum_j q_j^2 \left( 1 - \frac{\lambda_j^2}{(a - \lambda_j)^2} \right)
\;\Big|\;
\qb = V^\top \Omega^\top \vb,\ 
\vb \in \mathcal{E}_{\max},\ \|\vb\|_2 = 1
\right\}.
\end{aligned}
\end{equation}

Combining \eqref{der_first} and \eqref{eq:deri_second}, we obtain the subdifferential of $J(a)$ as stated in \eqref{eq:parJ}. This completes the proof.

\subsection{Proof of Proposition \ref{thm:moni}}

By Theorem \ref{thm:con}, the objective \(J(a)\) is convex on the feasible region. Then, for any feasible \(a_1, a_2\) and any \(g_1 \in \partial J(a_1)\), we have  
\[
J(a_2) \geq J(a_1) + g_1(a_2 - a_1).
\]  
Similarly, for any \(g_2 \in \partial J(a_2)\),  
\[
J(a_1) \geq J(a_2) + g_2(a_1 - a_2).
\]  
Adding the two inequalities yields  
\[
J(a_1) + J(a_2) \geq J(a_1) + J(a_2) + g_1(a_2 - a_1) + g_2(a_1 - a_2),
\]  
which simplifies to  
\[
(g_1 - g_2)(a_1 - a_2) \geq 0.
\]  
This completes the proof.
\subsection{Proof of Theorem \ref{thm:mono}}

\subsubsection{Proof of $g \leq 0$ for $g \in \partial J(a_{\rm low})$}

Let $\ub \in \mathcal{E}_{\max} \left( \Omega C(a) \Omega^\top \right)$ with $\|\ub\|_2 = 1$, and define $\qb = V^\top \Omega^\top \ub$. We have
\[
\ba
\sum_j [\qb]_j^2 \left( 1 - \frac{\lambda_j^2}{(a - \lambda_j)^2} \right) \leq\ &\sum_j [\qb]_j^2 \leq \qb^\top \qb = \ub^\top \Omega V V^\top \Omega^\top \ub \leq \ub^\top \Omega \Omega^\top \ub \leq \max_{\|\ub\|_2=1} \ub^\top \Omega \Omega^\top \ub = \|\Omega\|_2^2,
\ea
\]
where the third inequality follows from \eqref{eq:vv}.

Using the expression for $J(a)$ in \eqref{eq:parJ}, we obtain for any $g \in \partial J(a)$, it holds
\[
g \leq \frac{\eta s}{4} \left( 1 - \frac{\lambda_{\max}^2}{(a - \lambda_{\max})^2} \right) + \frac{1 - \eta}{4} \|\Omega\|_2^2.
\]

Since the neural network is non-zero, we have $s > 0$. Additionally, $\eta$ satisfies $
\eta = \gamma\big(1-\left( \frac{1}{4} \right)^{l-i}\big) < 1$. Next, consider $\eta > 0$. Letting
\[
a = \lambda_{\max} + \frac{\lambda_{\max}}{\sqrt{1 + \frac{1 - \eta}{\eta s} \|\Omega\|_2^2}},
\]
and substituting this value of $a$ into the inequality for $g$, we obtain
\[
\begin{aligned}
& \frac{\eta s}{4} \left( 1 - \frac{\lambda_{\max}^2}{(a - \lambda_{\max})^2} \right) + \frac{1 - \eta}{4} \|\Omega\|_2^2 \\
= & \frac{\eta s}{4} \left( 1 - \left( 1 + \frac{1 - \eta}{\eta s} \|\Omega\|_2^2 \right) \right) + \frac{1 - \eta}{4} \|\Omega\|_2^2 \\
= & -\frac{1 - \eta}{4} \|\Omega\|_2^2 + \frac{1 - \eta}{4} \|\Omega\|_2^2 = 0.
\end{aligned}
\]

Therefore, for $\eta > 0$ and the value of $a$ as specified, we conclude that for any $g \in \partial J(a)$, it holds
\[
g \leq \frac{\eta s}{4} \left( 1 - \frac{\lambda_{\max}^2}{(a - \lambda_{\max})^2} \right) + \frac{1 - \eta}{4} \|\Omega\|_2^2 = 0.
\]

\subsubsection{Proof of $g \geq 0$ for $g \in \partial J(a_{\rm up})$}

Substituting $a = 2\lambda_{\max}$ into the first term of the subdifferential of $J(a)$ in \eqref{eq:parJ}, we have
\[
\frac{\eta s}{4} \left( 1 - \frac{\lambda_{\max}^2}{(2\lambda_{\max} - \lambda_{\max})^2} \right) = \frac{\eta s}{4} (1 - 1) = 0.
\]

Now, consider any element inside the convex hull of the second term in \eqref{eq:parJ}. If $a = 2\lambda_{\max}$, for each $j$, we have
\[
1 - \frac{\lambda_j^2}{(2\lambda_{\max} - \lambda_j)^2} = \frac{(2\lambda_{\max} - \lambda_j)^2 - \lambda_j^2}{(2\lambda_{\max} - \lambda_j)^2} = \frac{4\lambda_{\max}(\lambda_{\max} - \lambda_j)}{(2\lambda_{\max} - \lambda_j)^2} \geq 0.
\]

Moreover, as $q_j^2 \geq 0$ for all $j$ we obtain
\[
\sum_j q_j^2 \left( 1 - \frac{\lambda_j^2}{(2\lambda_{\max} - \lambda_j)^2} \right) \geq 0.
\]

Hence, using equation \eqref{eq:parJ}, for any $g \in \partial J(2\lambda_{\max})$, we conclude that
$
g \geq 0.
$
This completes the proof.

\section{Experimental Resources}

Main experiments were conducted on a machine equipped with an Intel(R) Xeon(R) Gold 6530 CPU, using 8 available CPU cores and 62 GB system memory, together with an NVIDIA GeForce RTX 4090 GPU with 24 GB GPU memory. LipDiff was executed on the GPU, while all other methods were executed on the CPU. The total runtime over all methods and network depths was $74{,}841.87$ seconds ($20.79$ hours) for the random medium networks (Fig.~\ref{fig:random_medium_nn}), $387{,}573.71$ seconds ($107.66$ hours) for the random large networks (Fig.~\ref{fig:random_large_nn}), and $345{,}794.97$ seconds ($96.05$ hours) for the trained networks (Fig.~\ref{fig:trained_nn}).
In addition, training the networks on SVHN required another $155$ minutes, bringing the total computation time for the trained-network experiments to $355{,}094.97$ seconds ($98.64$ hours). The additional sanity checks required 230,948.33 seconds (64.15 hours) running LipMIP. 
Overall, the aggregate runtime across all experiments was $1{,}048{,}458.88$ seconds ($291.24$ hours).

\section{Broader Impacts}
\label{sec.broim}
This paper is primarily a theoretical and methodological study of fast Lipschitz estimation for feedforward neural networks. It has no direct societal impact.

%%%%%%%%%%%%%%%%%%%%%%%%%%%%%%%%%%%%%%%%%%%%%%%%%%%%%%%%%%%%

% Neurips终稿要加
% \newpage
% \input{checklist.tex}

\end{document}